\documentclass[10pt,twocolumn,letterpaper]{article}

\usepackage[pagenumbers]{cvpr} 

\usepackage{amssymb} %
\usepackage{amsmath}
\usepackage{multirow} %
\usepackage{booktabs}
\newcommand{\arch}[1]{\textsc{#1}}
\usepackage{xcolor}

\definecolor{cvprblue}{rgb}{0.21,0.49,0.74}
\usepackage[pagebackref,breaklinks,colorlinks,allcolors=cvprblue]{hyperref}

\def\confName{CVPR}
\def\confYear{2027}

\title{ProgStyle: Image Style Transfer via Progressive Filtering Attention}

\author{Hongda Liu\textsuperscript{1}, 
	Xianke Qiang\textsuperscript{2}, 
	Yang Yong\textsuperscript{1}, 
	Yiyuan Xie\textsuperscript{4}, 
	Yan Liu\textsuperscript{5},
	Jun Huang\textsuperscript{2},
	Ruihao Gong\textsuperscript{1,3},\thanks{Corresponding author: Ruihao Gong}
	\\ \textsuperscript{1}Sensetime Research, \textsuperscript{2}UESTC, \textsuperscript{3}BUAA, \textsuperscript{4}Xinhua Winshare, \textsuperscript{5}Southwest Petroleum University \\ {\tt\small \{liuhongda, gongruihao\}@sensetime.com}
}

\begin{document}
\maketitle
\begin{abstract}
	Attention mechanisms have achieved remarkable results in image style transfer due to their ability to model long-range dependencies. However, this feature-intensive modeling paradigm suffers from two limitations. (1) It computes attention between content tokens and all style tokens, including irrelevant ones, leading to suboptimal stylization results. (2) Global attention introduces significant computational overhead due to its quadratic complexity. Therefore, accurately selecting style tokens relevant to the current content query while avoiding redundant similarity computations remains a key challenge. However, directly identifying the most relevant style tokens in a single step is difficult due to the complex content–style correspondence. To address this issue, we propose a \textbf{Progressive Filtering Transformer (PFT)}, instantiated as \textbf{ProgStyle}, which progressively filters out irrelevant style tokens across stylization rounds via \textbf{Progressive Filtering Attention (PFA)}. PFA links attention maps across adjacent rounds to improve the consistency of content–style matching, enabling the model to focus on more informative style tokens while suppressing irrelevant ones. As a result, ProgStyle reduces computational cost while improving stylization quality. Extensive qualitative and quantitative experiments demonstrate that ProgStyle outperforms state-of-the-art methods in both effectiveness and efficiency.
\end{abstract}    
\section{Introduction}
\label{sec:intro}

Style transfer (ST) aims to synthesize images by combining the content of one image with the style of another. Classical statistical feature-matching methods~\cite{huang2017arbitrary,zhang2022exact} achieve promising results by aligning feature statistics, but often fail to capture diverse and spatially-aware style patterns, resulting in limited stylization fidelity at fine-grained regions. To address this, handful studies explore enlarging the receptive field of style features to enable richer style interactions across spatial locations. With the strong capability of modeling long-range dependencies, the attention mechanism~\cite{vaswani2017attention} has been incorporated into CNN-based backbones~\cite{park2019arbitrary,hong2023aespa} to improve content–style correspondence. Afterward, diffusion-based approaches~\cite{chung2024style} further leverage attention for ST, but at the cost of high computational overhead as numerous iterations are required.

\begin{figure}[t]
	\centering
	\includegraphics[width=1.0\columnwidth]{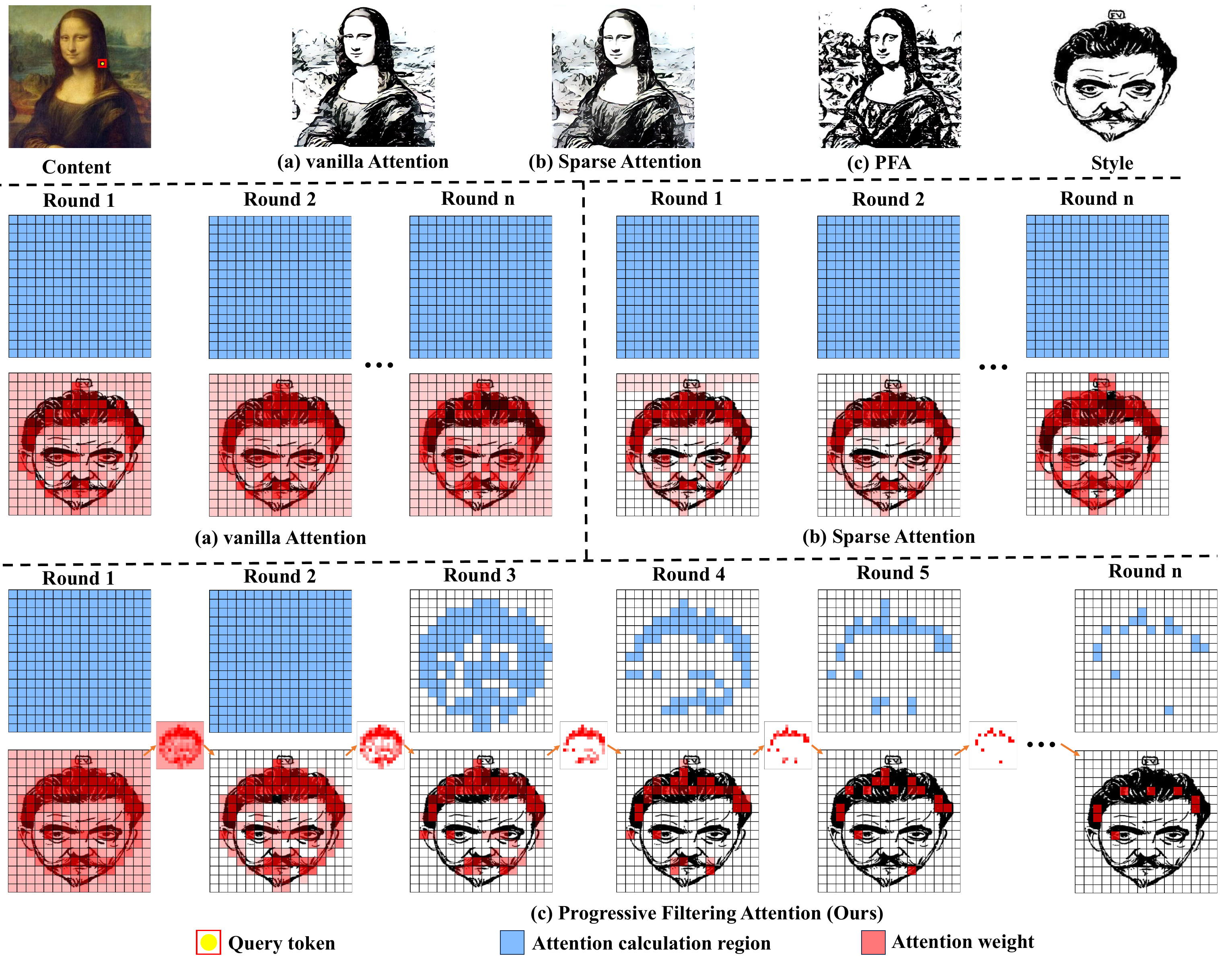}
	\vspace{-20pt}
	\caption{An illustration of different attention mechanisms using $256 \times 256$ content and style images. (a) vanilla Attention calculates attention weights with all style tokens and generates non-zero weights for both highly and less relevant tokens. (b) Sparse Attention is able to filter out the impact of less relevant tokens during token aggregation, but still requires the calculation of attention weights for all tokens. (c) Progressive Filtering Attention connects isolated attention maps, leveraging attention weights to better aggregate relevant tokens while skipping unnecessary computations.}
	\vspace{-16pt}
	\label{teaserfig}
\end{figure}

Recently, Transformers have been proven to be an effective backbone compared to CNNs in various computer vision tasks~\cite{dosovitskiy2020image,carion2020end}, and have been introduced into ST~\cite{deng2022stytr2,tang2023master} to achieve more harmonious stylization. At the core of content–style cross-attention is the feature aggregation paradigm, where attention maps guide the aggregation of style features to generate stylized representations. Mainstream methods perform attention over global style features and aggregate all style tokens, resulting in quadratic computational complexity. To mitigate this issue, some attempts adopt window-based partitioning~\cite{zhang2024s2wat} or simplify the architecture by removing the transformer decoder~\cite{zheng2024puff}. In reality, not all style tokens contribute equally to stylization, making it critical to emphasize relevant tokens while suppressing irrelevant ones. To this end, several methods explore advanced weighting strategies~\cite{zhu2023all,xu2023learning} to better exploit informative style tokens. Instead of aggregating all style tokens based on the similarity scores of vanilla attention, various elaborately designed weighting mechanisms reweight their contributions. By suppressing less relevant style tokens, these mechanisms improve both effectiveness and efficiency. While the pursuit of more rational attention weighting is conceptually appealing, effectively obtaining enhanced attention weights remains an unresolved challenge in ST fields.

Due to the progressive focusing characteristic of inherited attention maps, token importance can be iteratively refined through cascaded attention propagation~\cite{long2025progressive}. On top of this perspective, we seek to progressively suppress irrelevant style tokens by propagating attention information across stylization rounds, rather than computing attention independently at each round, which leads to noisy and inconsistent token matching. To this end, we propose Progressive Filtering Attention (PFA), which links attention maps across adjacent rounds, where the attention map in the current round inherits information from the previous one through cascaded multiplication. This cross-round attention propagation enables a more robust assessment of content–style correspondence: style tokens that are consistently relevant to the content are continuously enhanced with higher weights, while irrelevant ones are gradually suppressed. Additionally, by integrating attention information from multiple rounds, PFA reduces the influence of noisy or unstable responses in individual attention rounds, leading to more stable and accurate content–style matching. Meanwhile, this indicates that unimportant style tokens can be progressively filtered out from subsequent stylization, improving computational efficiency.

Due to the inherent sparsity of content-style correspondence, we further develop a Progressive Filtering Transformer (PFT) based on PFA. By leveraging the progressive reweighting mechanism of PFA, PFT refines the importance of style tokens across stylization rounds. Thereby, we introduce an explicit selection scheme, where informative style tokens are progressively emphasized while less relevant ones are filtered out for each content query. Notably, the Transformer parameters for style fusion are shared across different stylization rounds, avoiding model redundancy while promoting consistent stylization. As shown in Fig.~\ref{teaserfig} (c), PFT enables style tokens that are more relevant to the content query to actively participate in stylization, thereby producing higher-quality stylized results while filtering out disturbance from noisy or inconsistent matches. Meanwhile, by avoiding redundant similarity computations over unimportant tokens, PFT effectively reduces computational overhead. In contrast, vanilla Attention (Fig.~\ref{teaserfig} (a)) and Sparse Attention (Fig.~\ref{teaserfig} (b)) inevitably generate non-zero weights for less relevant style tokens, and suffer from high computational overhead.

In summary, our contributions are three-fold:
\begin{itemize}
	\item We propose PFT, a parameter-efficient progressive filtering Transformer for Style Transfer, instantiated as ProgStyle. By progressively filtering out irrelevant style tokens across stylization rounds with shared weights, it effectively reduces redundancy while maintaining a favorable balance between stylization quality and model efficiency.
	
	\item Within PFT, we design a progressive filtering attention (PFA) mechanism, which propagates attention across rounds to iteratively refine style token selection. It suppresses irrelevant style tokens while enhancing the contribution of relevant ones, leading to more accurate stylization.
	
	\item Extensive experiments demonstrate that ProgStyle outperforms existing methods in both stylization quality and efficiency. reducing computational cost by 72\% and inference latency by 10\% while obtaining consistent gains on stylization metrics.
\end{itemize}
\section{Related Work}
\label{sec:related}

\noindent\textbf{Attention-based ST.} Attention mechanisms, originally developed for natural language modeling~\cite{vaswani2017attention}, have been widely adopted in computer vision~\cite{zhao2024mccstn,zhang2024rethink} and introduced into image style transfer (ST) to overcome the limited receptive field and weak content–style interaction of CNN-based methods~\cite{huang2017arbitrary,zhang2022exact,chandran2021adaptive}. Early works incorporate attention into CNN-based ST for feature fusion, such as AAMS~\cite{yao2019attention}, SANet~\cite{park2019arbitrary}, and MANet~\cite{deng2020arbitrary}, while AdaAttN~\cite{liu2021adaattn} further improves content-style alignment via multi-level aggregation and point-wise normalization. Recent methods explore more advanced designs, including parametric style composition~\cite{wu2021styleformer}, aesthetic-aware attention~\cite{hong2023aespa}, distributed and coarse-to-fine attention~\cite{zhu2023all}, and low-complexity modeling~\cite{zhang2025hsi}. More recently, diffusion-based models leverage attention modulation for high-quality stylization, where training-free methods~\cite{chung2024style,ma2026stylefm,xu2025stylessp}, attention manipulation~\cite{zhou2025attention}, and modular designs~\cite{xing2025csgo,yang2026acid,zhu2026mixture} further enhance controllability and diversity.

\begin{figure*}[t]
	\centering
	\includegraphics[width=0.95\linewidth]{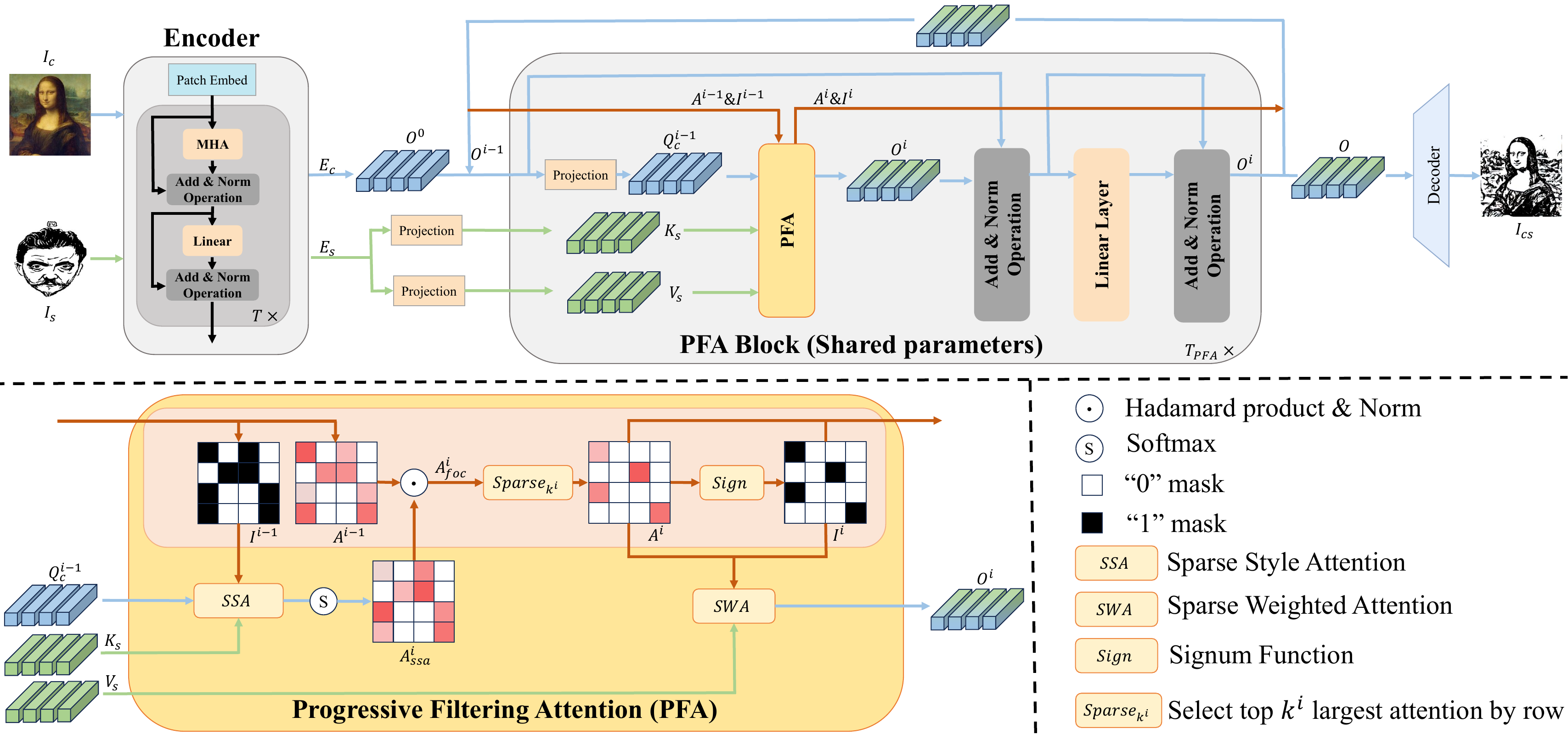}
	\vspace{-12pt}
	\caption{An overview of our ProgStyle framework }
	\label{architecture}
	\vspace{-20pt}
\end{figure*}

Furthermore, as Transformers have demonstrated strong performance in various vision tasks~\cite{dosovitskiy2020image,carion2020end}, they have been introduced into ST~\cite{deng2022stytr2,wang2022fine} for improved stylization. Recent works further enhance transformer-based ST in terms of controllability, efficiency, and flexibility, including controllable or few-shot stylization~\cite{tang2023master}, hierarchical local–global modeling~\cite{zhang2024s2wat}, efficient feature decoupling~\cite{zheng2024puff}, and multimodal text-guided stylization~\cite{chen2025trtst}. Unlike existing methods, which adopt isolated attention in each Transformer layer (\emph{i.e.}, each stylization round), we propose a PFA scheme. It connects attention maps across stylization rounds to identify consistently attended regions, thereby progressively filtering the most relevant style tokens.

\noindent\textbf{Transformer with Sparse Attention.} Dense attention in Transformers often introduces interactions between irrelevant regions, reducing both efficiency and effectiveness. To address this, existing works progressively enhance sparse attention from local to global modeling. Early approaches restrict attention to local regions through window-based designs~\cite{liu2021swin,liang2021swinir,zhang2024s2wat}, improving efficiency but limiting global context. To alleviate this limitation, subsequent methods expand the receptive field and information flow by enlarging window sizes~\cite{zhou2023srformer} and enabling cross-window interactions~\cite{chen2022cross}. They further incorporate sparse token selection within windows~\cite{liao2023tkwinformer,long2025progressive} to focus on informative tokens. More recent approaches extend to global sparse attention, which selects the most relevant tokens from the entire feature map via Top-$k$ selection~\cite{wang2022kvt,chen2023learning,gupta2021memory}, with recent extensions of incorporating hierarchical Top-$k$ scheme~\cite{zhou2025trainable} or structured sparse approximations~\cite{zhang2025sla} for improved efficiency. We propose PFT for Style Transfer, which filters out irrelevant style tokens and focus on key tokens through PFA, thereby reducing the impact of irrelevant features on stylization results and the computational effort.

\section{Methodology}
\label{sec:Methodology}

\subsection{Overall Architecture}

\label{overarchi}

Our ProgStyle consists of a Style Transformer Encoder, a Content Transformer Encoder, a PFA block and a decoder. First the content image $\mathbf{I}_c \in \mathbb{R}^{3\times H_c \times W_c}$ and style image $\mathbf{I}_s \in \mathbb{R}^{3\times H_s \times W_s}$ are fed to encoders. Specifically, $\mathbf{I}_c$ is first patchified to $\hat{\mathbf{E}}_c \in \mathbb{R}^{d\times \frac{H_c}{p} \times \frac{W_c}{p}}$. Then $\hat{\mathbf{E}}_c$ is reshaped to $\hat{\mathbf{E}}_c \in \mathbb{R}^{L_c \times d}$, where $L_c=\frac{H_c}{p} \times \frac{W_c}{p}$. Subsequently, a two-stage multi-head Transformer is utilized to encode $\hat{\mathbf{E}}_c$, generating the general content embedding $\mathbf{E}_c \in \mathbb{R}^{L_c \times d}$. Similarly, $\mathbf{E}_s \in \mathbb{R}^{L_s \times d}$ is generated in the same manner as $\mathbf{E}_c$.

$\mathbf{E}_c$ and $\mathbf{E}_s$ are fed into the Progressive Filtering Attention (PFA) block for multiple stylization rounds. In each round $i$, $k_i$ style tokens are selected from $\mathbf{E}_s$ according to the PFA map inherited from the previous round for attention computation. This progressively refines the candidate style token set by emphasizing relevant tokens while discarding less relevant ones. Notably, the same PFA block is reused across all rounds via weight sharing, reducing model size and ensuring consistent stylization patterns. Moreover, since the style embedding $\mathbf{E}_s$ remains unchanged across rounds, the style-dependent key $\mathbf{K}_s$ and value $\mathbf{V}_s$ are computed once and reused in all subsequent rounds, improving inference efficiency. Finally, the stylized embedding $\mathbf{O}$ is fed to the decoder to generate the stylized image $\mathbf{I}_{cs} \in \mathbb{R}^{3 \times H_c \times W_c}$.

\subsection{Progressive Filtering Attention}

As shown in Fig.~\ref{architecture}, in the $i$-the stylization round, the stylized embedding $\mathbf{O}^{i-1} \in \mathbb{R}^{{L_c}\times {d}}$ is
fed into PFA block to obtain query $\mathbf{Q}_c^{i-1} \in \mathbb{R}^{{L_c}\times {d}}$. Moreover, the PFA map from the previous round $\mathbf{A}^{i-1} \in \mathbb{R}^{{L_c}\times {L_s}}$ and high-relevant mask map $\mathbf{I}^{i-1} \in \mathbb{R}^{{L_c}\times {L_s}}$ are also included in round $i$.

\subsubsection{Progressive Style Attention}

Based on the previous high-relevant mask map $\mathbf{I}^{i-1}$, it's able to identify unimportant positions before attention generation. Therefore, we can calculate attention on high-relevant regions between content $\mathbf{Q}_c^{i-1}$ and style $\mathbf{K_s}$, which also avoids unnecessary computations. The process is defined as follows:
\begin{equation}
	\mathbf{A}^i_{ssa} = \operatorname{Softmax}(\operatorname{SSA}(\mathbf{Q}_c^{i-1}, \mathbf{K}_s, \mathbf{I}^{i-1})),
\end{equation}
where $\operatorname{SSA}$ denotes Sparse Style Attention, $\mathbf{A}^i_{ssa} \in \mathbb{R}^{{L_c}\times {L_s}}$. Specifically, $\mathbf{A}^i_{ssa}(m,n)$ is calculated with $\mathbf{Q}_c^{i-1}(m,:)$ and $\mathbf{K}_s(n,:)^T$ only if $\mathbf{I}^{i-1}(m,n)=1$, otherwise $\mathbf{A}^i_{ssa}(m,n)$ is set to 0. As the stylization rounds progress, for each query token, only the $k^{i-1}$ most relevant style tokens from the previous round are retained to construct the mask map $\mathbf{I}^{i-1}$. As the sparse prior $\mathbf{I}^{i-1}$ becomes progressively sparser, the computational overhead is significantly reduced.

\subsubsection{Cross Round Filtering Attention}

Previous Transformer-based methods~\cite{deng2022stytr2,zheng2024puff} obtain attention maps merely from the similarities between content and style embeddings in the current stylization round, without persistent guidance from cross-round historical attention. This makes the attention distribution at each round highly dependent on current features, and thus more easily disturbed by local noise and feature variations. Consequently, the corresponding style regions for the same content region may change across rounds, preventing the model from progressively concentrating on truly relevant regions. To address this issue, we propose to inherit attention weights from previous rounds, leading to progressively filtering attention across rounds:
\begin{equation}
	\mathbf{A}_{foc}^i = \operatorname{Norm}\!\left(\mathbf{A}^{i-1} \odot \mathbf{A}_{\mathrm{ssa}}^{i}\right),
\end{equation}
where $\mathbf{A}^i_{foc} \in \mathbb{R}^{{L_c}\times {L_s}}$. And $\operatorname{Norm}(\cdot)$ represents the row-wise normalization operation, ensuring the summation of each row to be 1. This mechanism uses the previous-round attention as a prior, yielding two main benefits. \textit{\textbf{(1) Consistent Content Preservation}}: It preserves highly relevant regions confirmed by consecutive stylization rounds while suppressing unstable content-style matches without historical support. This improves the stability of content-style correspondences and encourages the model to capture stable structural correspondences rather than coarse visual similarity, thereby better preserving the semantic structure and spatial layout of the content image. \textit{\textbf{(2) Reliable Style Token Selection}}: By incorporating historical attention, token similarity is evaluated from both current round response and cross-round consistency. Accordingly, style tokens highly similar to content tokens across rounds are retained and assigned larger attention weights, while low-similarity or unstable style tokens are gradually suppressed.

\subsubsection{Progressive Attention Aggregation}

Inspired by top-$k$ sparse attention~\cite{child2019generating,chen2023learning,gupta2021memory},  we only keep $k^i$ maximum attention weights in $\mathbf{A}_{foc}^{i}$ to obtain attention map $\mathbf{A}^{i}$ for the $i$-th round.
\begin{equation}
	\mathbf{A}^{i} = \operatorname{Sparse}_{k^i}\!\left(\mathbf{A}^i_{foc} \right),
\end{equation}
where $\mathbf{A}^i \in \mathbb{R}^{{L_c}\times {L_s}}$. And $\operatorname{Sparse}_{k^i}(\cdot)$ is the sparsification operation that selects the
top $k^i$ values in each row, and others are set to 0. Then the mask map $\mathbf{I}^{i}$ of current round is defined as:
\begin{equation}
	\mathbf{I}^{i} = \operatorname{Sign}\!\left( \mathbf{A}^{i} \right),
\end{equation}
where $\mathbf{I}^i \in \mathbb{R}^{{L_c}\times {L_s}}$. And $\operatorname{Sign}(\cdot)$ refers to generate a binary index matrix according to the sign of the input matrix. Then, the output matrix $\mathbf{O}^i$ in the $i$-th stylization round is as follows:
\begin{equation}
	\mathbf{O}^i = \operatorname{SWA}(\mathbf{A}^{i}, \mathbf{V}_s, \mathbf{I}^{i}),
\end{equation}
where $\operatorname{SWA}$ denotes Sparse Weighted Attention, and $\mathbf{O}^i \in \mathbb{R}^{L_c \times d}$ denotes the output feature matrix at the $i$-th stylization round. 
For each query token, $\mathbf{I}^i$ retains $k^i$ non-zero entries per row, selecting the corresponding $k^i$ most relevant style tokens from $\mathbf{V}_s$ for sparse weighted aggregation. This per-query budget is independent of input resolution: higher-resolution inputs enlarge the candidate style-token set, while each query still aggregates only $k^i$ selected style tokens.
Numerically, $\mathbf{O}^i$ is equivalent to $(\mathbf{A}^i \odot \mathbf{I}^i)\mathbf{V}_s$. During computation, only the entries with $\mathbf{I}^i(m,n)=1$ participate in the computation, whereas the others are skipped.
Accordingly, each element of $\mathbf{O}^i$ can be written as
\begin{equation}
	\mathbf{O}^i(m,t)=\sum_{n:\,\mathbf{I}^i(m,n)=1}\mathbf{A}^i(m,n)\mathbf{V}_s(n,t).
\end{equation}

Note that, there is no previous attention map in the $1$-st stylization round. The stylized input feature $\mathbf{O}^0$ and mask map $\mathbf{I}^{0}$ are initialized with content embedding $\mathbf{E}_c$ and all-ones matrix, respectively. Thereby, SSA operation is equivalent to the standard attention calculation, and $\mathbf{A}_{foc}^1=\mathbf{A}^1_{ssa}$.

\subsubsection{Discussion}

Compared with previous methods~\cite{deng2022stytr2,zhang2024s2wat}, the proposed PFA has 2 benefits. \textit{\textbf{(1) Progressive Filtering}}: 
At each stylization round, the attention distribution is constrained by the retained entries from the previous round, followed by top-$k$ sparsification.
This process progressively suppresses less relevant style tokens while preserving the most informative ones, gradually refining the matching set across rounds. This leads to more stable and consistent content-style correspondences, rather than being disturbed by noisy or weakly related matches. \textit{\textbf{(2) Computational efficiency}}: Instead of computing dense attention over all $L_s$ style tokens, the proposed method restricts attention calculation to a subset of $k^i$ selected tokens, which reduces the computational cost and strikes a trade-off between efficiency and stylization quality.

\subsection{Computational Complexity}

We assume that $k^{1}=L_s$. With the mask map $\mathbf{I}^i$ propagating shallow attention information to deeper layers, the number of retained tokens is progressively reduced as $k^i = \alpha k^{i-1}$, where $\alpha$ controls the proportion of tokens most relevant to each query. Then the computational complexity of $i$-th round is defined as:
\begin{equation}
	\Omega^i(PFA)=L_cd^2 + (\alpha^{i-1}+\alpha^{i-2})L_cL_sd.
\end{equation}
Moreover, the $i$-th round computational complexity of vanilla attention and sparse attention is as follows:
\begin{equation}
	\Omega^i(VA)=(L_c+2L_s)d^2 + 2L_cL_sd,
\end{equation}
\begin{equation}
	\Omega^i(SPA)=(L_c+2L_s)d^2 + (1+\alpha)L_cL_sd.
\end{equation}
Their first term represents the computational complexity of the projection layers. Benefiting from the weight-sharing mechanism, our ProgStyle only calculates $\mathbf{K}_s$ and $\mathbf{V}_s$ once before stylization rounds, thereby reducing the overall computational overhead. And the second term is the complexity of core attention computation. Obviously, since $\alpha$ is less than 1, this term decreases exponentially with stylization rounds. For example, with $\alpha=0.5$, the computational complexity of attention is reduced to just $6.25\%$ of the original after 5 rounds.

\subsection{Loss Function}

\begin{figure*}[t]
	\centering
	\includegraphics[width=1\textwidth]{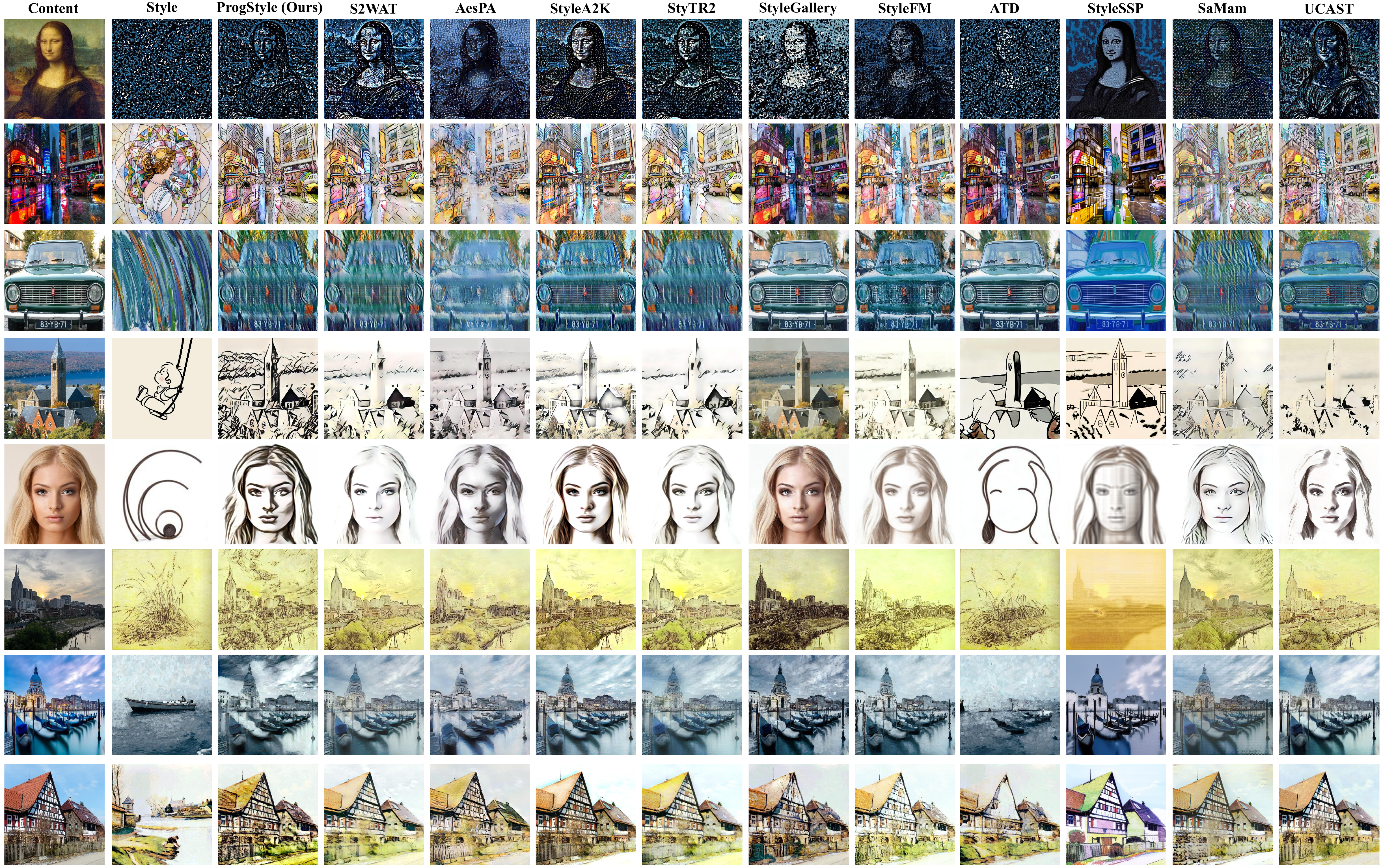}
	\vspace{-20pt}
	\caption{Visual comparison with previous state-of-the-art methods. Both content and style inputs have a resolution of $512\times512$ pixels.}
	\label{visual_comparison}
	\vspace{-20pt}
\end{figure*}

The overall loss function consists of a content term, a style term, and identity terms, which is defined as follows:
\begin{align}
	\label{loss_fun}
	\mathcal{L}=\mathcal{L}_{c} + \lambda_{s}\mathcal{L}_{s}+\lambda_{id1}\mathcal{L}_{id1}+\lambda_{id2}\mathcal{L}_{id2}, 
\end{align}
where $\lambda_{s}$, $\lambda_{id1}$ and $\lambda_{id2}$ are set to $10$, $70$ and $1$, respectively.

\noindent\textbf{Content loss and style loss:} Similar to previous works \cite{deng2022stytr2,deng2021arbitrary,liu2025samam}, we define content and style loss as follows:
\begin{align}
	\mathcal{L}_{c}=\sum_{l \in \{l_c\}}||\phi^l(\mathbf{I}_{cs})-\phi^l(\mathbf{I}_c)||_2,
\end{align}
\begin{align}
	\mathcal{L}_{s}=\sum_{l \in \{l_s\}}(||\mu(\phi^l(\mathbf{I}_{cs}))-\mu(\phi^l(\mathbf{I}_s))||_2 + \notag \\
	||\sigma(\phi^l(\mathbf{I}_{cs}))-\sigma(\phi^l(\mathbf{I}_s))||_2),
\end{align}
where $\phi^l(\cdot)$ refers to features extracted from the $l$-th layer in a pre-trained VGG-19~\cite{simonyan2014very}.  $\mu(\cdot)$ and $\sigma(\cdot)$ denote the mean and variance of extracted features, respectively.

\noindent\textbf{Identity loss:} In order to learn more accurate content and style information, we adopt identity loss~\cite{deng2022stytr2,hong2023aespa}:
\begin{align}
	\mathcal{L}_{id1}=&||\mathbf{I}_{cc}-\mathbf{I}_c||_2 + ||\mathbf{I}_{ss}-\mathbf{I}_s||_2, \notag \\
	\mathcal{L}_{id2}=&\sum_{l \in \{l_{id}\}}(\phi^l(\mathbf{I}_{cc})-\phi^l(\mathbf{I}_{c})||_2 + ||\phi^l(\mathbf{I}_{ss})-\phi^l(\mathbf{I}_{s})||_2),
\end{align}
where $\mathbf{I}_{cc}$ (or $\mathbf{I}_{ss}$) refers to the output image synthesized from two with the same content (or style) images.

\section{Experiments}
\label{sec:Experiments}

\subsection{Experimental Setup}

\subsubsection{Implementation Details}

The content/style embedding dimension $d$ and patch size $p$ are set to 256 and 16, respectively. At inference, ProgStyle performs 5 stylization rounds, with the number of retained attention values per query (\emph{i.e.}, $k^i$) set to $[256, 128, 64, 32, 16]$. Increasing the input resolution enlarges the candidate token set, while the prescribed per-query attention budget in each round remains unchanged. During training, we use MS-COCO~\cite{lin2014microsoft} and WikiArt~\cite{phillips2011wiki} as the content and style datasets, respectively. Training images are resized to $256\times256$ pixels, and 4 content-style image patch pairs are randomly sampled per mini-batch. We train the whole model using Adam~\cite{kingma2014adam} for $1M$ iterations, with an initial learning rate of $1\times10^{-4}$, halved every $0.25M$ iterations. All quantitative metrics, including stylization quality and inference efficiency, are evaluated at an input resolution of $512\times512$ pixels.

\subsubsection{Evaluation Metrics} 

Following the protocol of SaMam~\cite{liu2025samam}, we use ArtFID~\cite{wright2022artfid} and content feature structural distance (CFSD) as metrics. Specifically, ArtFID is equal to $(1+\text{LPIPS}) \times (1+\text{FID})$, while LPIPS measures content fidelity while FID assesses the style similarity.

\subsection{Comparison with Prior Arts}

We compare our ProgStyle to recent state-of-the-art ST methods, including CNN based (EFDM~\cite{zhang2022exact}, UCAST~\cite{zhang2023unified}, AesFA~\cite{kwon2024aesfa}, AdaConv~\cite{chandran2021adaptive}), Mamba based (MambaST~\cite{botti2025mamba}, SaMam~\cite{liu2025samam}), Diffusion based (StyleID~\cite{chung2024style}, StyleSSP~\cite{xu2025stylessp}, ATD~\cite{zhou2025attention}, CSGO~\cite{xing2025csgo}, StyleFM~\cite{ma2026stylefm}, StyleExpert~\cite{zhu2026mixture}, StyleGallery~\cite{he2026stylegallery}) and Attention based methods (StyTR2~\cite{deng2022stytr2}, StyleA2K~\cite{zhu2023all}, S2WAT~\cite{zhang2024s2wat}, AesPA~\cite{hong2023aespa}, AdaAttN~\cite{liu2021adaattn}, StyleFormer~\cite{wu2021styleformer}, STTR~\cite{wang2022fine}). We obtain the results of the methods by following their official code with default configurations.

\subsubsection{Qualitative Comparison} 

We show the visual comparisons in Fig.~\ref{visual_comparison}. It can be observed that our ProgStyle captures global properties (\emph{e.g.}, textures and colors) from style images. And it also pays attention on local geometry of style patterns (\emph{e.g.}, speckles in the $1^{st}$ row and stripes in the $2^{nd}-3^{rd}$ rows). In addition
to sufficient style information, our method keeps content structures accurately (\emph{e.g.}, $4^{th}$ and $5^{th}$ rows) and achieves higher perceptual quality (\emph{e.g.}, $6^{th}$-$8^{th}$ rows). In contrast, other Attention based methods suffer from content distortion (\emph{e.g.}, $3^{rd}$ row of AesPA) and biased stylization (\emph{e.g.}, $8^{th}$ row of StyleA2K). Furthermore, Diffusion based methods struggle to keep a trade-off between style capture (\emph{e.g.}, $3^{rd}$ row of StyleGallery) and content preservation (\emph{e.g.}, $5^{th}$ row of ATD). Mamba and CNN based methods are also hard to achieve satisfied results. More qualitative comparisons are provided in the supplementary material.

\subsubsection{Quantitative Comparison} We resort to some quantitative metrics to better evaluate the proposed method.

\noindent\textbf{(1) Stylization Quality:}  We randomly collect 40 content images and
40 style images to synthesize 1600 stylized images for each
method and show their average metric scores in Table~\ref{quantitative_comparison}. It can be observed that CNN based methods face great challenges to build long-range dependency, resulting in limited stylization capacity. And Mamba based methods provide only marginal improvements (\emph{e.g.}, SaMam). Furthermore, Diffusion based methods utilize attention mechanism to better fuse content and style features. However, they exhibit high variance and instability across metrics, resulting imbalanced performance (\emph{e.g.}, consistent content preservation but limited style extraction of StyleGallery). Attention-based methods achieve relatively better performance but remain constrained by insufficient style token utilization. In contrast, benefiting from PFA, our ProgStyle connects isolated attention maps across the stylization rounds. This helps the model to consistently focus on high-relevant style tokens while filtering out irrelevant ones. With the support of informative style tokens, our ProgStyle achieves best results on the 4 quality metrics, indicating that it can transfer sufficient style patterns while better preserving the content details.

\noindent\textbf{(2) Efficiency:} As shown in Table~\ref{quantitative_comparison}, our ProgStyle achieves the notable performance gains with competitive computation quantity and inference time. Diffusion based methods require amount of time for DDIM inversions and sampling costs. CNN-based methods stack more convolution layers to extract deep image features, at the cost of high computational overhead. And Mamba based methods are also time-consuming. In contrast, in terms of MACs and inference time, our method outperforms other methods. And the model size of ProgStyle is second only to those of a CNN based method (\emph{i.e.}, AesFA). This is because our progressive filtering scheme removes irrelevant style tokens, allowing fewer but more informative tokens to participate in stylization. Thereby, it preserves the long-range dependency modeling of the attention mechanism while maintaining high inference efficiency, further demonstrating the effectiveness of our method.

\begin{table*}[t]
	\scriptsize
	\renewcommand{\arraystretch}{0.925}
	\caption{Quantitative comparison of ST methods. The best and second-best results are highlighted in \textcolor{red}{red} and \textcolor{blue}{blue}, respectively. Runtime and MACs are evaluated on a single NVIDIA H100 GPU.}
	\vspace{-19pt}
	\begin{center}
		\resizebox{\linewidth}{!}{
			\begin{tabular}{l|c c c c|c c c }
				\hline
				\multirow{2}{*}{\textbf{Methods}}
				
				& \multicolumn{4}{c|}{\textbf{Stylization Quality}}
				& \multicolumn{3}{c}{\textbf{Inference Efficiency}}
				\\
				\cline{2-8}
				& LPIPS $\downarrow$ & FID $\downarrow$ & ArtFID $\downarrow$ & CFSD $\downarrow$
				& MACs (G) $\downarrow$ & Time $\downarrow$ & Params (M) $\downarrow$ \\
				\hline
				\hline
				
				\multicolumn{8}{c}{\textbf{CNN based}} \\
				\hline
				AdaConv (CVPR'21) & 0.451 & 29.45 & 44.18 & 0.355 &  145.7 & 46ms  & 62.8 \\
				EFDM (CVPR'22)& 0.440 & 27.61 & 41.20 & 0.347 & 63.3 & 23ms  & 7.0 \\
				UCAST (TOG'23) & 0.418 & 27.11 & 39.86 & 0.343 & 142.4  & 41ms & 10.5 \\
				AesFA (AAAI'24)  & 0.447 & 31.71 & 47.33 & 0.370 & \textcolor{blue}{50.0}  & \textcolor{blue}{20ms} & \textcolor{red}{3.2} \\
				\hline
				
				\multicolumn{8}{c}{\textbf{Mamba based}} \\
				\hline
				MambaST (WACV'25) & 0.443 & 29.91 & 44.60  & 0.368 & 859.9  & 120ms & 40.0 \\
				SaMam (CVPR'25) & 0.425 & 28.16 & 41.55 & 0.362 & 77.1  & 32ms & 18.5 \\
				\hline

				\multicolumn{8}{c}{\textbf{Diffusion based}} \\
				\hline
				StyleID (CVPR'24) & 0.449 & 27.60 & 41.44 & 0.361 & 61978 & 26s & 1066 \\
				StyleSSP (CVPR'25) & 0.611 & 34.02 & 56.42 & 0.423 & 393824  & 133s  & 7226 \\
				ATD (CVPR'25) & 0.559 & \textcolor{blue}{24.11} & 39.15 & 0.402 & 341494 & 82s & 1066 \\
				CSGO (NeurIPS'25) & 0.712 & 44.18 & 77.35 & 0.586 & 118878 & 50s & 7657 \\
				StyleFM (AAAI'26)  & 0.427 & 26.38 & 39.07 & 0.352 & 63453 & 29s  & 1066 \\
				StyleExpert (CVPR'26) & 0.625 & 40.36 & 67.21 & 0.467 & 3793893 & 202s  & 18054 \\
				StyleGallery (CVPR'26)  & \textcolor{blue}{0.394} & 35.25 & 50.53 & \textcolor{blue}{0.303} & 387558  & 118s  & 1528 \\
				
				\hline
				
				\multicolumn{8}{c}{\textbf{Attention based}} \\
				\hline
				AdaAttN (ICCV'21) & 0.452 & 28.89 & 43.40 & 0.327 & 293.2  &  65ms & 26.6 \\
				StyleFormer (ICCV'21) & 0.445 & 30.15 & 45.01 & 0.366 & 172.1  & 28ms  &  19.9 \\
				STTR (ACCV'22) & 0.424 & 29.22 & 43.03 & 0.351 & 110.3  & 47ms  & 40.9 \\
				StyTR2 (CVPR'22) & 0.416 & 26.43 & 38.84 & 0.340 & 399.2  & 148ms  & 35.7 \\
				StyleA2K (ICCV'23)  & 0.402 & 26.60 & 38.70 & 0.315 & 291.4  & 50ms  & 24.1 \\
				AesPA (ICCV'23) & 0.435 & 27.88 & 41.44 & 0.358 & 334.3  & 89ms  & 24.2 \\
				S2WAT (AAAI'24)  & 0.414 & 25.12 & \textcolor{blue}{36.93} & 0.334 & 582.6  & 103ms  & 65.0 \\
				\textbf{ProgStyle (Ours)}  & \textcolor{red}{0.383} & \textcolor{red}{23.30} & \textcolor{red}{33.61} & \textcolor{red}{0.291} &  \textcolor{red}{14.0} & \textcolor{red}{18ms}  & \textcolor{blue}{4.1} \\
				\hline
			\end{tabular}
		}
	\end{center}
	\vspace{-26pt}
	\label{quantitative_comparison}
\end{table*}


\begin{table}[t]
	\centering
	\small
	\renewcommand{\arraystretch}{0.5}
	\setlength{\tabcolsep}{5pt}
	
	\caption{User study results (votes; higher is better). Participants selected their preferred result for content fidelity, style similarity (global color and local patterns), and overall preference, yielding 2000 votes per criterion.}
	\vspace{-10pt}
	
	\resizebox{\linewidth}{!}{
		\begin{tabular}{l|ccc}
			\toprule
			\textbf{Method}
			& \textbf{Content}
			& \textbf{Style}
			& \textbf{Overall} \\
			\midrule
			
			S2WAT        & 241 & 187 & 314 \\
			AesPA        &  51 &  56 &  46 \\
			StyleA2K     & 167 & 226 & 201 \\
			StyTR2       & 193 & 132 & 129 \\
			StyleGallery & 298 & 103 & 247 \\
			StyleFM      &  82 & 158 & 163 \\
			ATD          &  64 & 286 & 106 \\
			StyleSSP     &  32 &  39 &  23 \\
			SaMam        & 126 &  63 &  68 \\
			UCAST        & 109 &  79 &  91 \\
			\midrule
			
			ProgStyle (Ours)
			& \textcolor{red}{637}
			& \textcolor{red}{671}
			& \textcolor{red}{612} \\
			\bottomrule
		\end{tabular}
	}
	\vspace{-20pt}
	\label{tab_user_study}
\end{table}

\noindent\textbf{(3) Subjective User Study:} As a subjective task, users' preferences are crucial for our method. We conducted a user study with 40 participants, each evaluating 11 methods on 50 content--style pairs. As shown in Table~\ref{tab_user_study}, ProgStyle received the most votes across all three criteria.

\begin{table*}[t]
	\centering
	\scriptsize
	\renewcommand{\arraystretch}{0.7}
	\setlength{\tabcolsep}{5pt}
	
	\caption{Ablation study on proposed components.}
	\vspace{-10pt}
	
	\resizebox{\textwidth}{!}{
		\begin{tabular}{c|l|cccc|ccc}
			\toprule
			& \textbf{Config}
			& LPIPS $\downarrow$
			& FID $\downarrow$
			& ArtFID $\downarrow$
			& CSFD $\downarrow$
			& MACs (G) $\downarrow$
			& Time (ms) $\downarrow$
			& Params (M) $\downarrow$ \\
			\midrule
			
			\arch{a} & ProgStyle (Ours)
			& \textcolor{red}{0.383}
			& \textcolor{red}{23.30}
			& \textcolor{red}{33.61}
			& \textcolor{red}{0.291}
			& \textcolor{red}{14.0}
			& \textcolor{red}{18}
			& \textcolor{red}{4.1} \\
			\midrule
			
			\arch{b} & vanilla Attn.
			& 0.410 & 26.25 & 38.42 & 0.325
			& 23.8 & 32 & 4.1 \\
			
			\arch{c} & Top-$k$ Sparse Attn.
			& 0.416 & 25.89 & 38.08 & 0.338
			& 18.8 & 25 & 4.1 \\
			\midrule
			
			\arch{d} & \emph{w/o} CRFA
			& 0.391 & 24.90 & 36.03 & 0.304
			& 14.0 & 18 & 4.1 \\
			
			\arch{e} & \emph{w/o} WS
			& 0.395 & 24.03 & 34.92 & 0.310
			& 15.2 & 20 & 10.0 \\
			
			\bottomrule
		\end{tabular}
	}
	\vspace{-18pt}
	\label{tab_ablation}
\end{table*}

\subsection{Model Analysis}

\noindent\textbf{Effectiveness of PFA.} We design PFA to help effectively filter out irrelevant style tokens while maintaining informative ones. To demonstrate its contribution, we conduct experiments to compare PFA with vanilla and Top-$k$ Sparse Attention.

\begin{figure}[t]
	\centering
	\includegraphics[width=1.0\columnwidth]{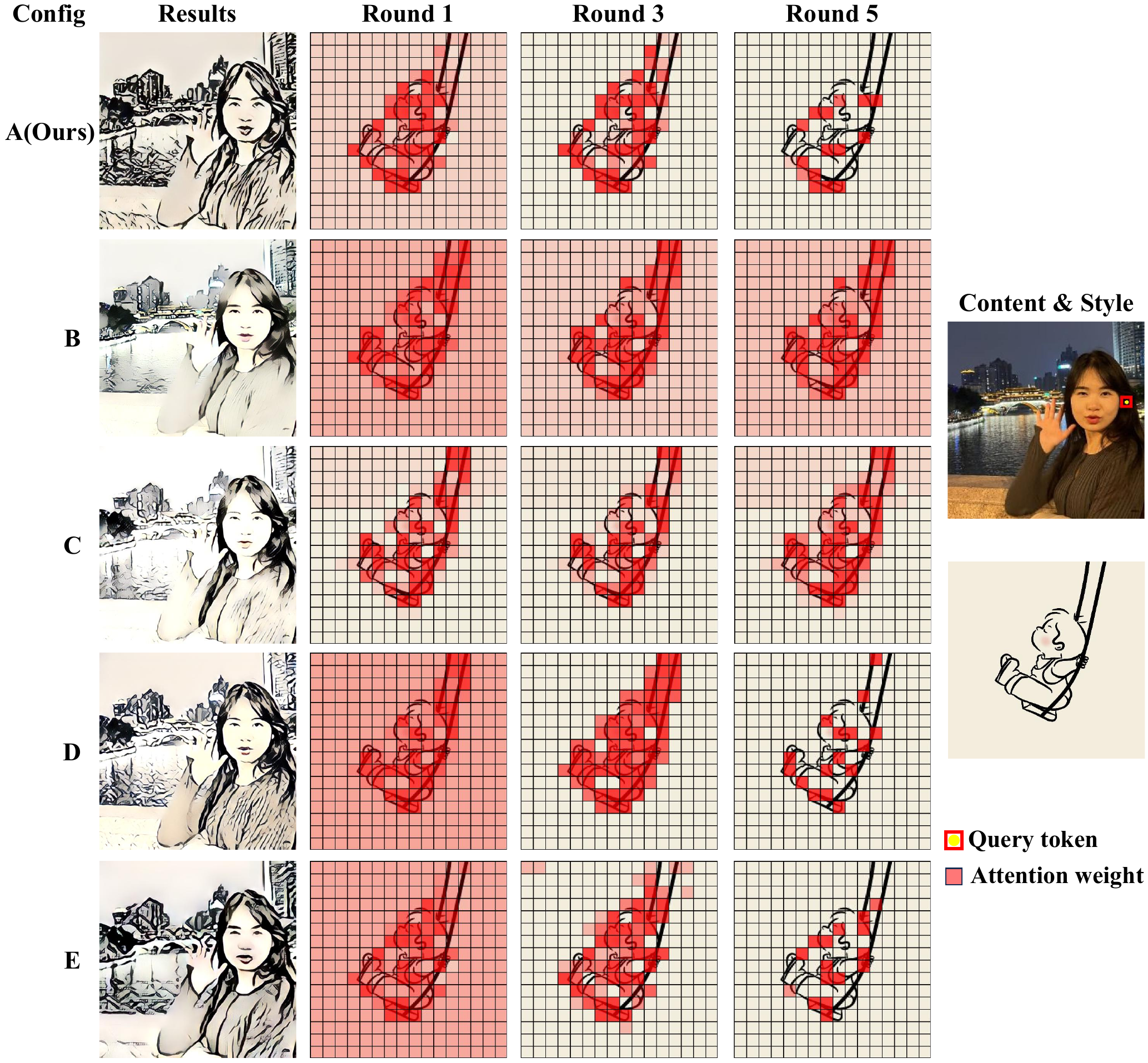}
	\vspace{-18pt}
	\caption{Ablation study on different configurations. Both content and style inputs have a resolution of $256\times256$ pixels. Please zoom in for the best view.}
	\label{visual_ablation}
	\vspace{-24pt}
\end{figure}

\textbf{(1) PFA vs. vanilla Attention:} We replace PFA by vanilla Attention to obtain Config.~B. As shown in Table~\ref{tab_ablation}, Config.~B achieves much higher FID, indicating limited style extraction capacity. Furthermore, Fig.~\ref{teaserfig} and Fig.~\ref{visual_ablation} demonstrate that Config.~B fails to preserve content details and reproduce suitable style patterns. This is because all the style tokens participate in the stylization process, resulting in introduction of irrelevant information and redundant feature aggregation. Moreover, vanilla Attention also introduces more heavy computational overhead (\emph{i.e.}, 23.8G vs. 14.0G) and longer inference time (\emph{i.e.}, 32ms vs. 18ms) than PFA.

\textbf{(2) PFA vs. Top-$k$ Sparse Attention:} We further replace PFA by Top-$k$ Sparse Attention to obtain Config.~C. The value of $k$ is set to half the number of style tokens $k^1$ in PFA, which is 128. In Table~\ref{tab_ablation}, Config.~C jointly increases ArtFID and CSFD, indicating a notable performance drop. As shown in the visual results, Config.~C incorrectly retains color information from the content image (\emph{e.g.}, background in Fig.~\ref{teaserfig}), while capturing inaccurate style information (\emph{e.g.}, biased image contrast in Fig.~\ref{visual_ablation}). Moreover, it also faces challenges to maintain content details. Although Sparse Attention partially filters out irrelevant style tokens, it fails to establish consistent and stable content–style correspondences and still retains irrelevant tokens (see attention maps in Fig.~\ref{teaserfig} and Fig.~\ref{visual_ablation}). In contrast, ProgStyle produces higher-quality stylized results with less content distortion and more accurate style patterns, while achieving superior inference efficiency.

\noindent\textbf{Cross Round Filtering Attention (CRFA).} As a key component of PFA, CRFA is designed for stable and reliable content-style matching. To validate its effectiveness, we remove CRFA to obtain Config.~D. As shown in Table~\ref{tab_ablation}, Config.~D achieves significantly higher ArtFID and CSFD than ProgStyle. We further provide visual results in Fig.~\ref{visual_ablation}. It can be observed that CRFA reproduces the image color and contrast more closed to the style image, while preserving content details and produces sharper edges of higher perceptual quality. Moreover, Config.~A exhibits relatively high-variance attention weights (\emph{e.g.}, the attention map in round 3 and 5). This is because CRFA gradually suppresses the weights of irrelevant style tokens while emphasizing high-relevant ones across stylization rounds by cascaded multiplications. This scheme clearly differentiates token importance and enables effective sparse selection of relevant tokens, thereby facilitating efficient modeling of long-range dependencies. In contrast, Config.~D produces nearly uniform attention weights, failing to distinguish token importance and thus leading to less discriminative representations. Consequently, Config.~A achieves better performance.

\noindent\textbf{Weight-sharing (WS) Scheme.} We introduce the WS scheme for consistently extracting stylization patterns and avoiding model redundancy. To demonstrate its effectiveness, we replace WS scheme by consecutive independent PFA blocks to obtain Config.~E. In Fig.~\ref{visual_ablation}, it can be observed that Config.~E suffers from more significant artifacts, indicating insufficient modeling of style information. Furthermore, quantitative results in Table~\ref{tab_ablation} also shows that Config.~E produces unsatisfied stylized images. 
Moreover, ProgStyle achieves a substantially smaller model size than Config.~E (\emph{i.e.}, 4.1M vs. 10.0M), and reduces computational overhead by reusing $\mathbf{K}_s$ and $\mathbf{V}_s$ computed only once, demonstrating superior efficiency.

\begin{table}[t]
	\centering
	\scriptsize
	\renewcommand{\arraystretch}{0.95}
	\caption{Ablation study on filtering ratio $\alpha$.}
	\vspace{-10pt}
	
	\resizebox{\linewidth}{!}{
		\begin{tabular}{l|cccc}
			\toprule
			\textbf{Filtering ratio $\alpha$} & LPIPS $\downarrow$ & FID $\downarrow$ & ArtFID $\downarrow$ & CSFD $\downarrow$ \\
			\midrule
			0.25 & 0.402 & 24.01 & 35.06 & 0.310  \\
			
			0.50 (Ours) & \textcolor{red}{0.383} & \textcolor{red}{23.30} & \textcolor{red}{33.61} & \textcolor{red}{0.291} \\

			0.75 & 0.396 & 24.35 & 35.39 &  0.304 \\
			1.00 & 0.389 & 25.06 & 36.20 & 0.296 \\
			\bottomrule
		\end{tabular}
	}
	\vspace{-18pt}
	\label{tab_alpha}
\end{table}

\noindent\textbf{Filtering Ratio $\alpha$.} We examine the effect of the filtering ratio $\alpha$ in Table~\ref{tab_alpha}. Among the evaluated settings, $\alpha=0.50$ achieves the best results across all four metrics and is therefore adopted as our default setting. Qualitative comparisons are provided in the supplementary material.

\noindent\textbf{Adaptability to input resolution:} Figures~\ref{teaserfig} and~\ref{visual_ablation} present stylization results with the inputs at $256\times256$ resolution, while Fig.~\ref{visual_comparison} uses $512\times512$ inputs. These qualitative results demonstrate that ProgStyle supports different input resolutions with the same per-query attention budgets of $[256,128,64,32,16]$. Higher resolutions enlarge the candidate style-token set. Each query still aggregates a fixed number of style tokens per round. Thus, the same masking schedule applies across resolutions without increasing the sparse aggregation cost per query.

\section{Conclusion}
\label{sec:Conclusion}

In this paper, we investigate improving style token selection within the attention mechanism for ST. To this end, we propose a novel ProgStyle framework, which iteratively filters out irrelevant style tokens across stylization rounds. Specifically, we introduce a PFA mechanism that refines and propagates attention maps from previous rounds, enabling the model to emphasize relevant style tokens while suppressing the influence of redundant ones. Built upon this, we develop a parameter-efficient Transformer (PFT) with shared weights, which enhances attention quality while reducing redundant computation, achieving a better trade-off between stylization performance and inference efficiency. Experimental results show that our model achieves state-of-the-art performance for ST task.

\clearpage

{
    \small
    \bibliographystyle{ieeenat_fullname}
    \bibliography{main}
}

\clearpage

\clearpage

\twocolumn[
\begin{center}
	\LARGE\bfseries
	ProgStyle: Image Style Transfer via Progressive Filtering Attention
	\\
	-- Supplementary Material --
\end{center}
\vspace{1em}
]
\section{Effects of filtering ratio.}

\begin{figure*}[t]
	\centering
	\includegraphics[width=1.0\textwidth]{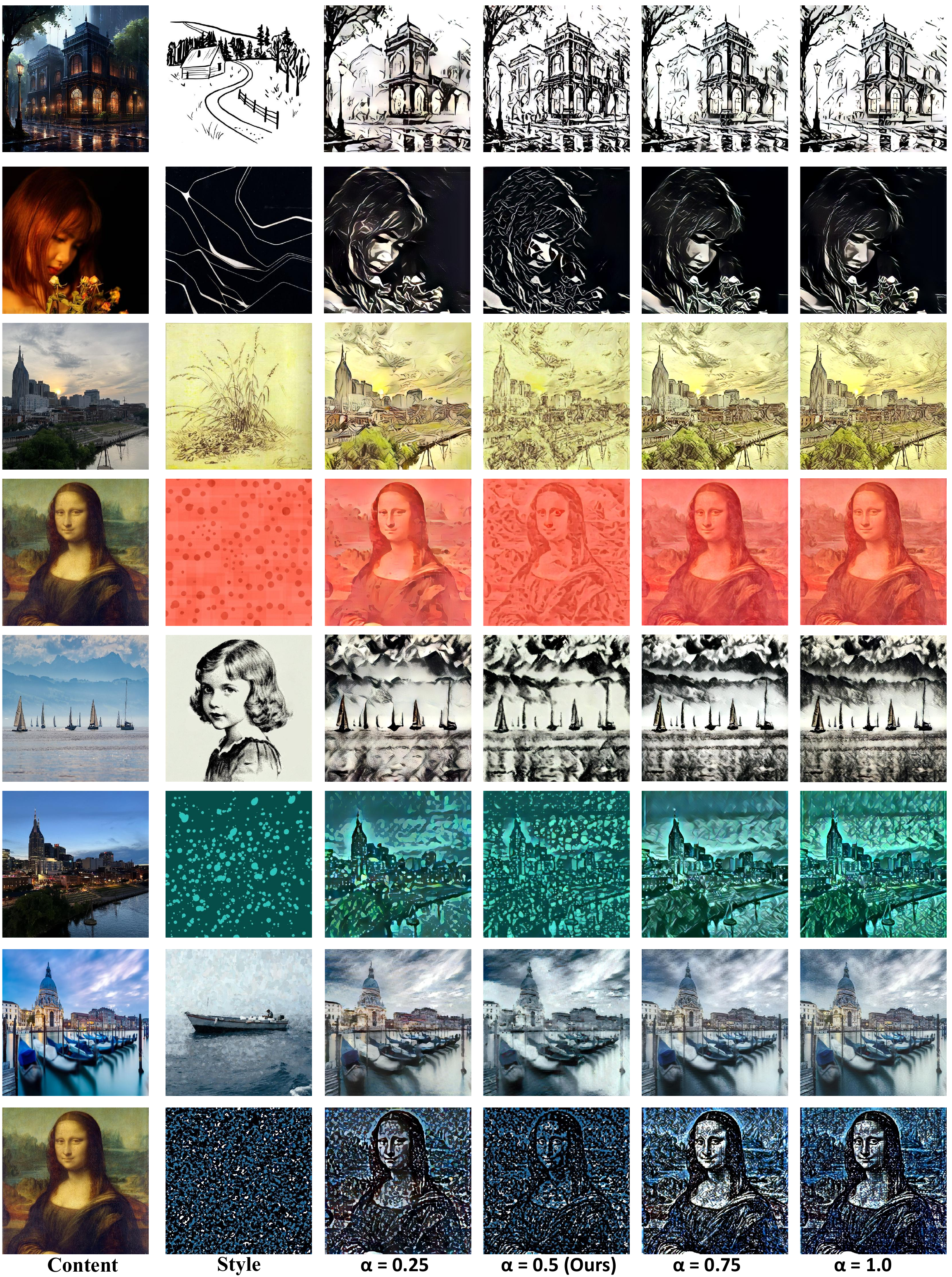}
	\caption{Visual comparisons on the filtering ratio $\alpha$. Zoom in for best view}
	\label{alpha1}
\end{figure*}

\begin{figure*}[t]
	\centering
	\includegraphics[width=1.0\textwidth]{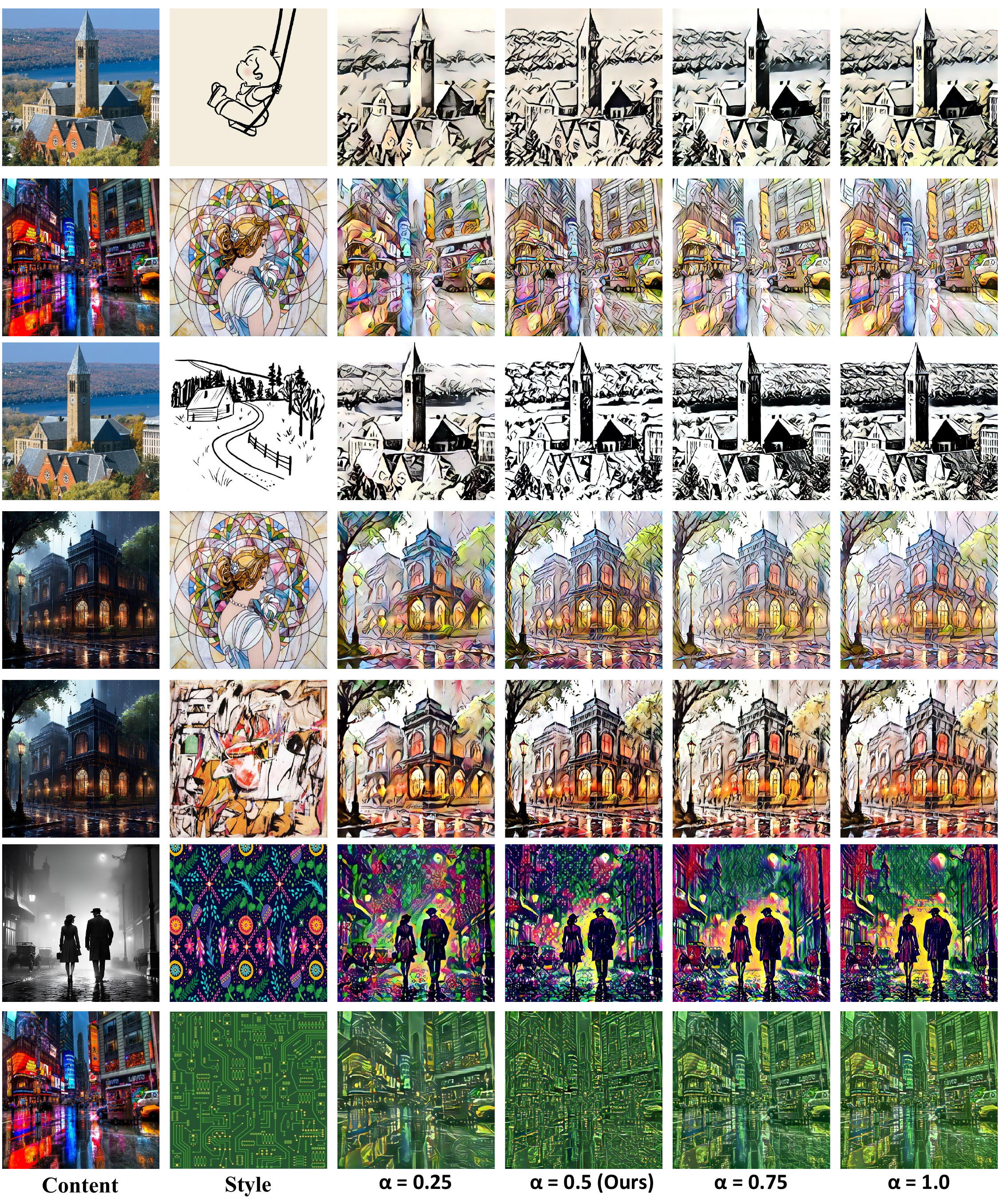}
	\caption{Visual comparisons on the filtering ratio $\alpha$. Zoom in for best view}
	\label{alpha2}
\end{figure*}

As discussed in Sec. 3.3, the filtering ratio parameter $\alpha$ controls the proportion of style tokens most relevant to each query. To validate its effectiveness, we conduct an ablation study on the ratio $\alpha$. Specifically, we set filtering parameter $\alpha$ to 0.25, 0.5, 0.75 and 1.00 (retained attention values $k^i$ is $[256, 64, 16, 4, 1]$, $[256, 128, 64, 32, 16]$, $[256, 192, 144, 108, 81]$ and $[256, 256, 256, 256, 256]$, respectively), and then re-train corresponding model variants. Moreover, we evaluate the quantitative and qualitative metrics on $512\times512$ input resolution. The results are shown in Table~\ref{tab_alpha} in the main paper and Fig.~\ref{alpha1}-\ref{alpha2}.

As shown in Table~\ref{tab_alpha}, model performance is optimal when $\alpha$ is around 0.5. The experimental results indicate that both excessively large and small values of $\alpha$ can hinder effective style token selection, further resulting in suboptimal attention distributions. A small $\alpha$ aggressively reduces the number of retained style tokens, causing the loss of informative style tokens and impairing subsequent attention propagation. This leads to incomplete attention modeling. In contrast, a large $\alpha$ retains excessive irrelevant style tokens, introducing noisy style information into attention computation. Figure ~\ref{alpha1} and \ref{alpha2} further show that $\alpha=0.5$ achieves better content preservation while producing more faithful stylization results, leading to improved perceptual quality.

\section{Additional attention visualizations}

\begin{figure*}[t]
	\centering
	\includegraphics[width=1.0\textwidth]{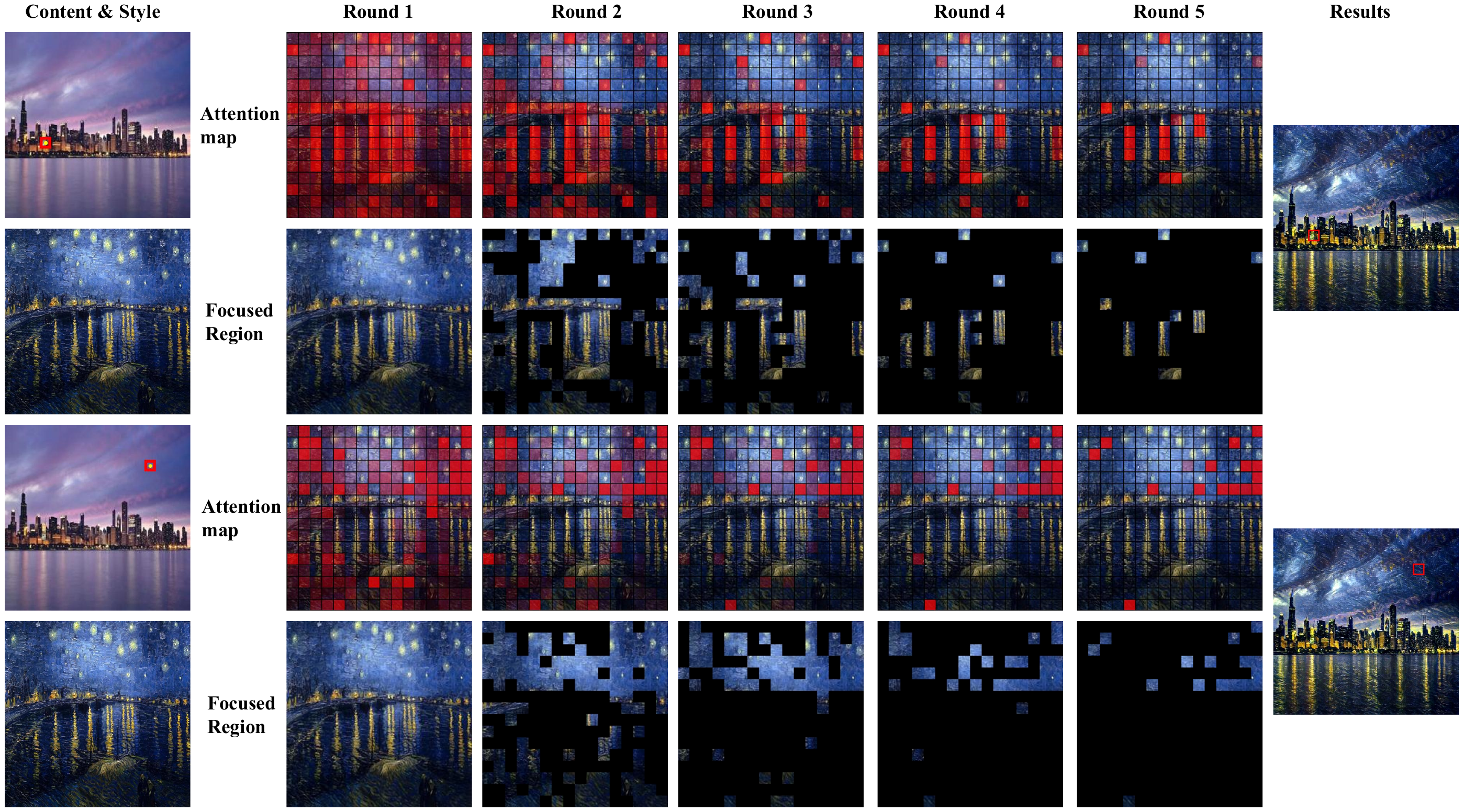}
	\caption{Additional visualizations of the attention maps and focused regions. Both content and style inputs have a resolution of $256\times256$ pixels.}
	\label{attentionvisual}
\end{figure*}
\begin{figure*}[t]
	\centering
	\includegraphics[width=1.0\textwidth]{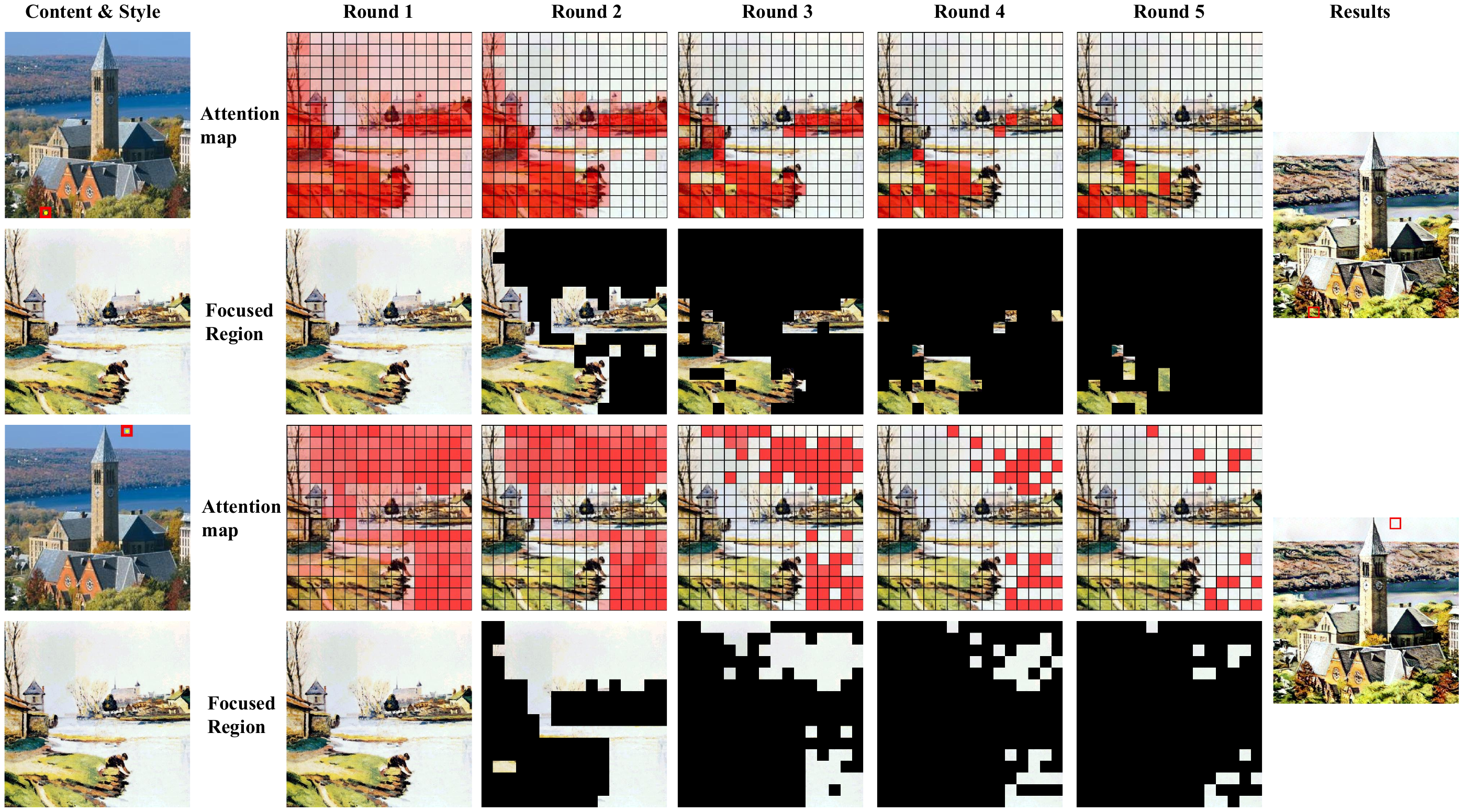}
	\caption{Additional visualizations of the attention maps and focused regions. Both content and style inputs have a resolution of $256\times256$ pixels.}
	\label{attentionvisual2}
\end{figure*}
\begin{figure*}[t]
	\centering
	\includegraphics[width=1.0\textwidth]{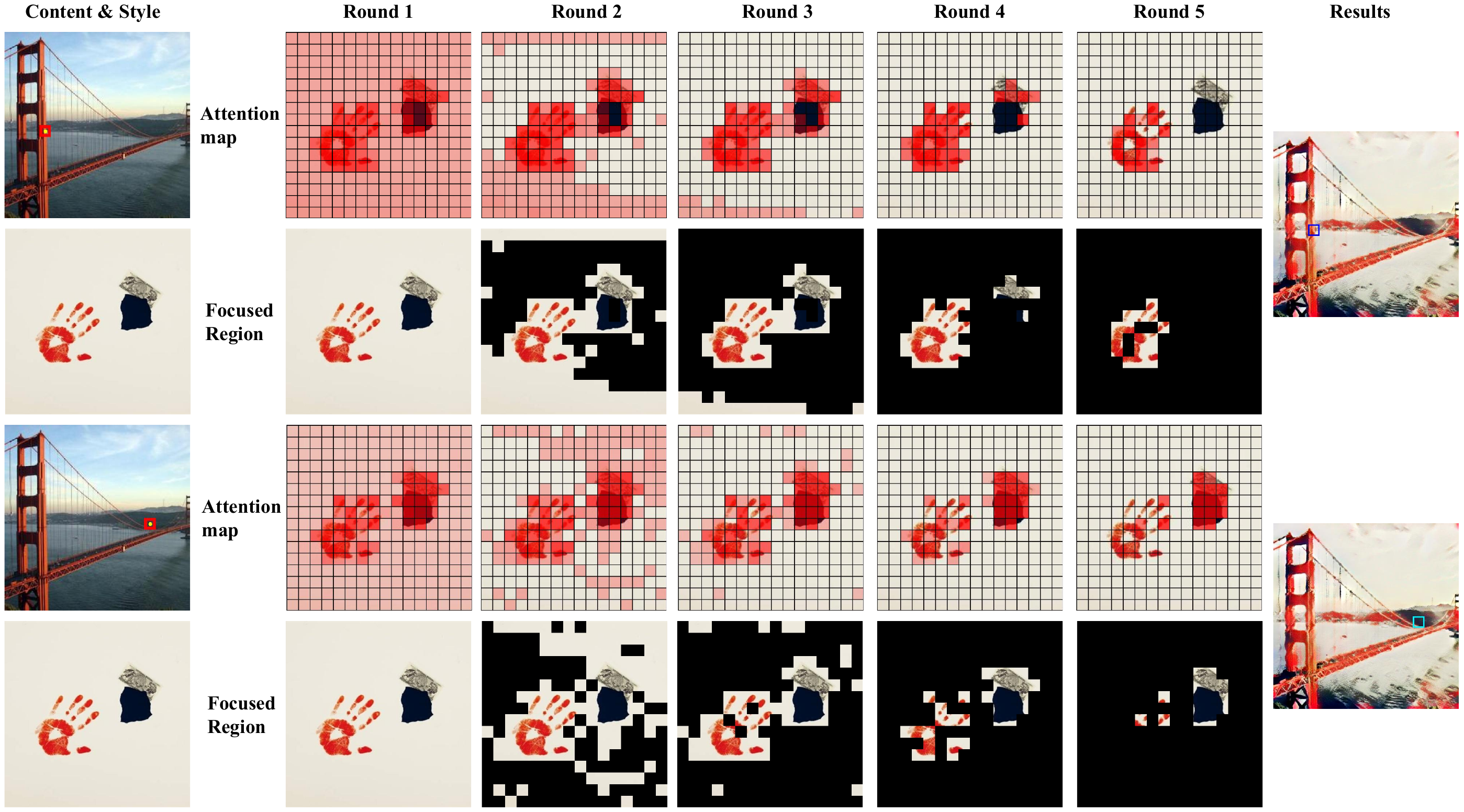}
	\caption{Additional visualizations of the attention maps and focused regions. Both content and style inputs have a resolution of $256\times256$ pixels.}
	\label{attentionvisual3}
\end{figure*}
\begin{figure*}[t]
	\centering
	\includegraphics[width=1.0\textwidth]{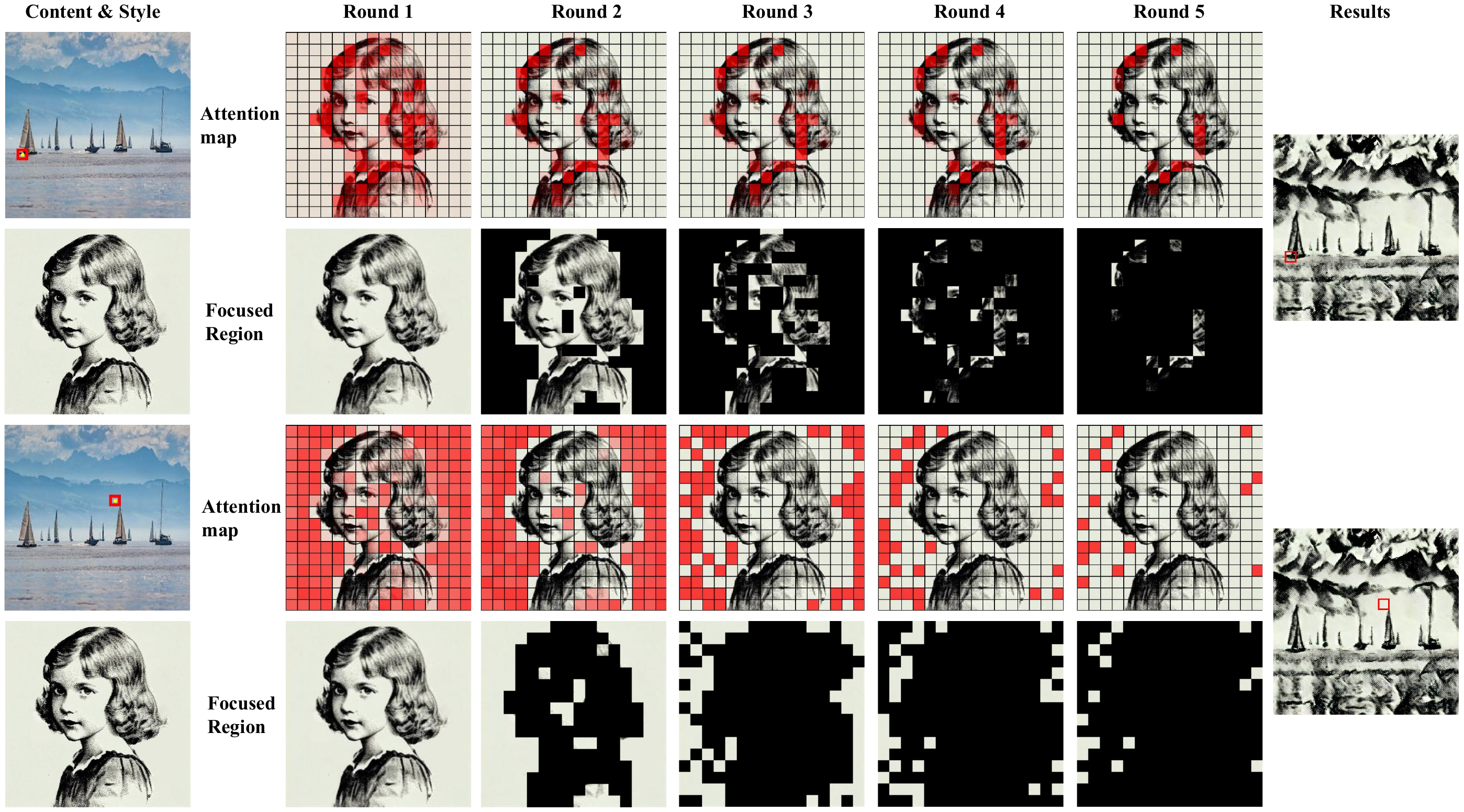}
	\caption{Additional visualizations of the attention maps and focused regions. Both content and style inputs have a resolution of $256\times256$ pixels.}
	\label{attentionvisual4}
\end{figure*}
\begin{figure*}[t]
	\centering
	\includegraphics[width=1.0\textwidth]{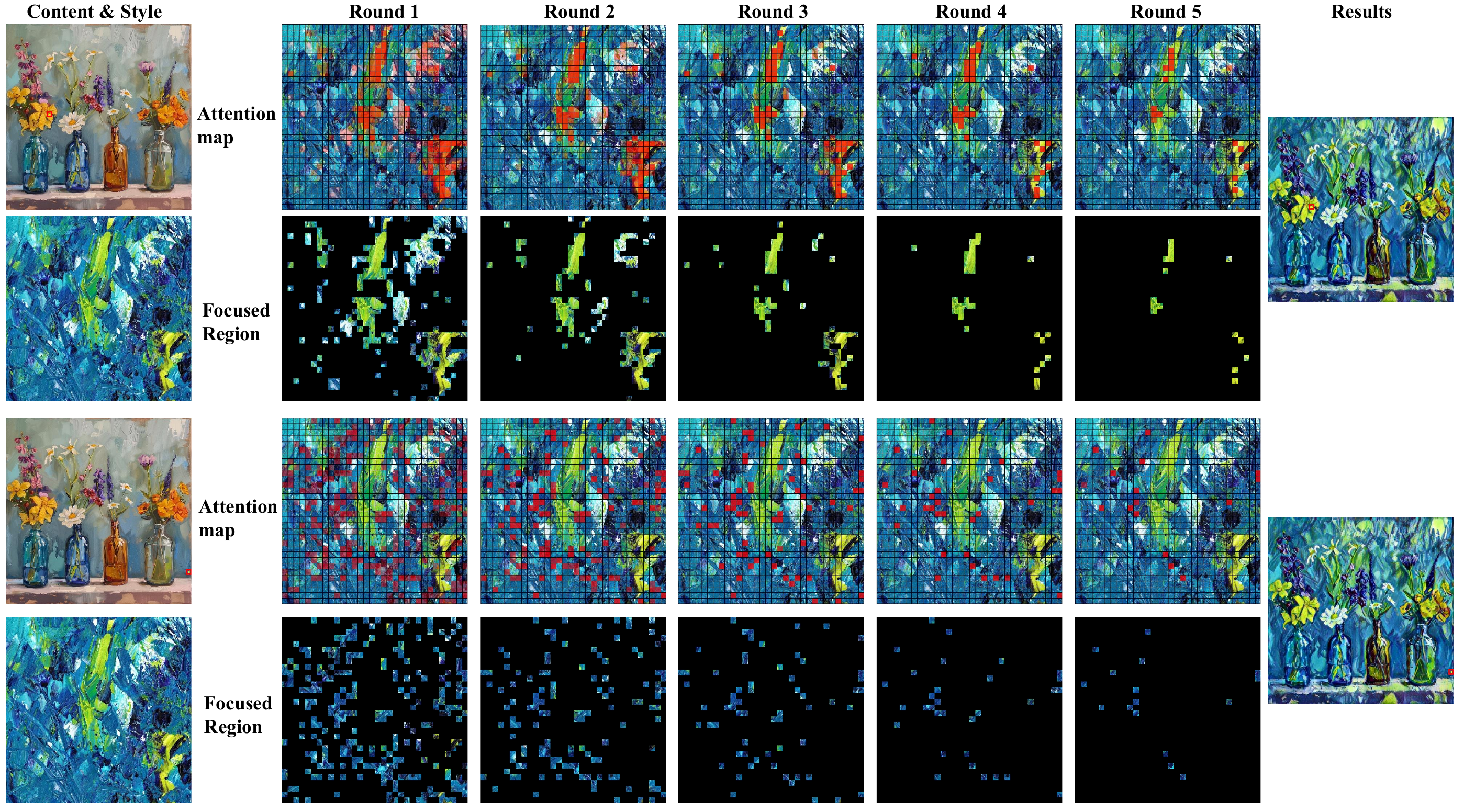}
	\caption{Additional visualizations of the attention maps and focused regions. Both content and style inputs have a resolution of $512\times512$ pixels.}
	\label{attentionvisual5}
\end{figure*}
\begin{figure*}[t]
	\centering
	\includegraphics[width=1.0\textwidth]{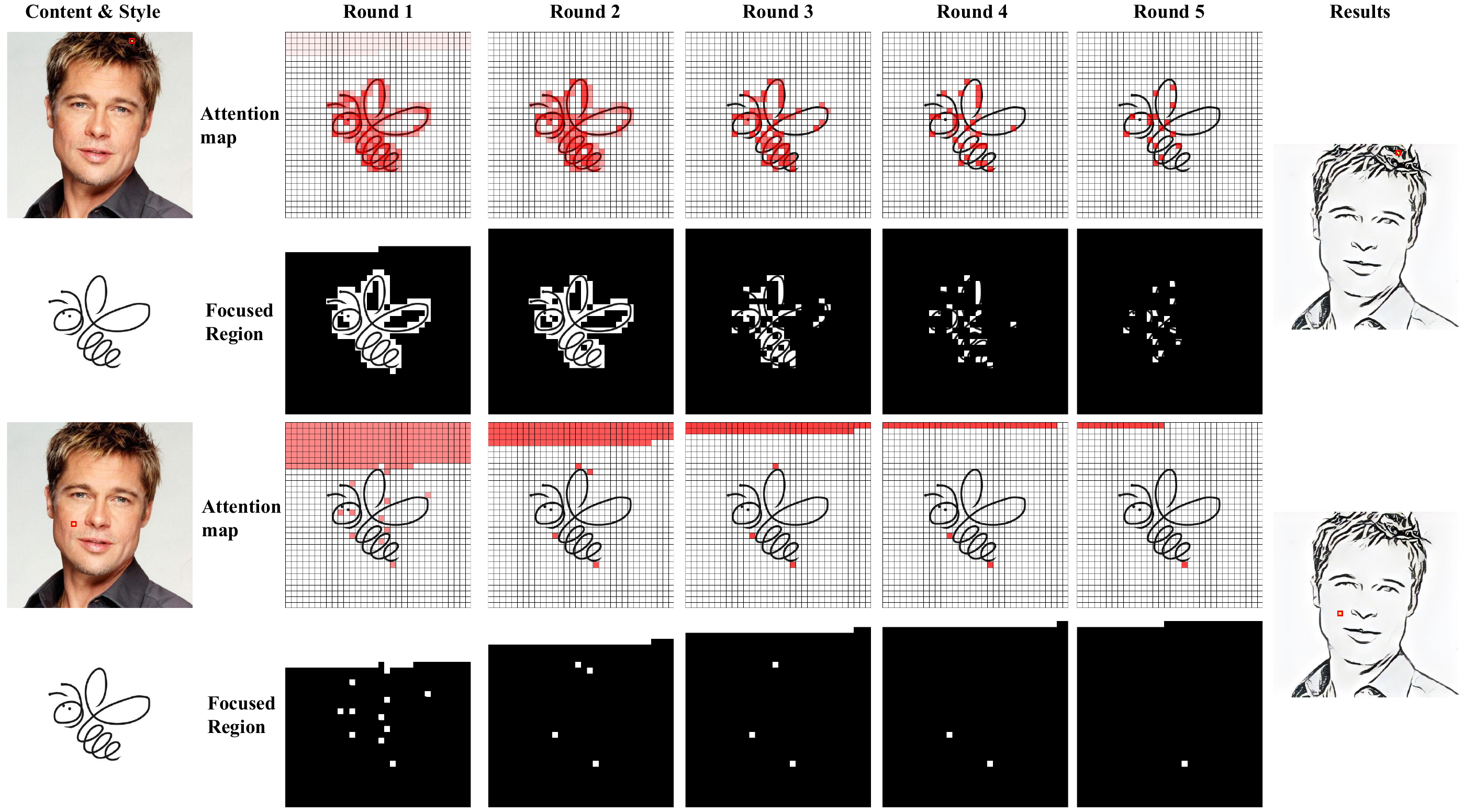}
	\caption{Additional visualizations of the attention maps and focused regions. Both content and style inputs have a resolution of $512\times512$ pixels.}
	\label{attentionvisual6}
\end{figure*}
\begin{figure*}[t]
	\centering
	\includegraphics[width=1.0\textwidth]{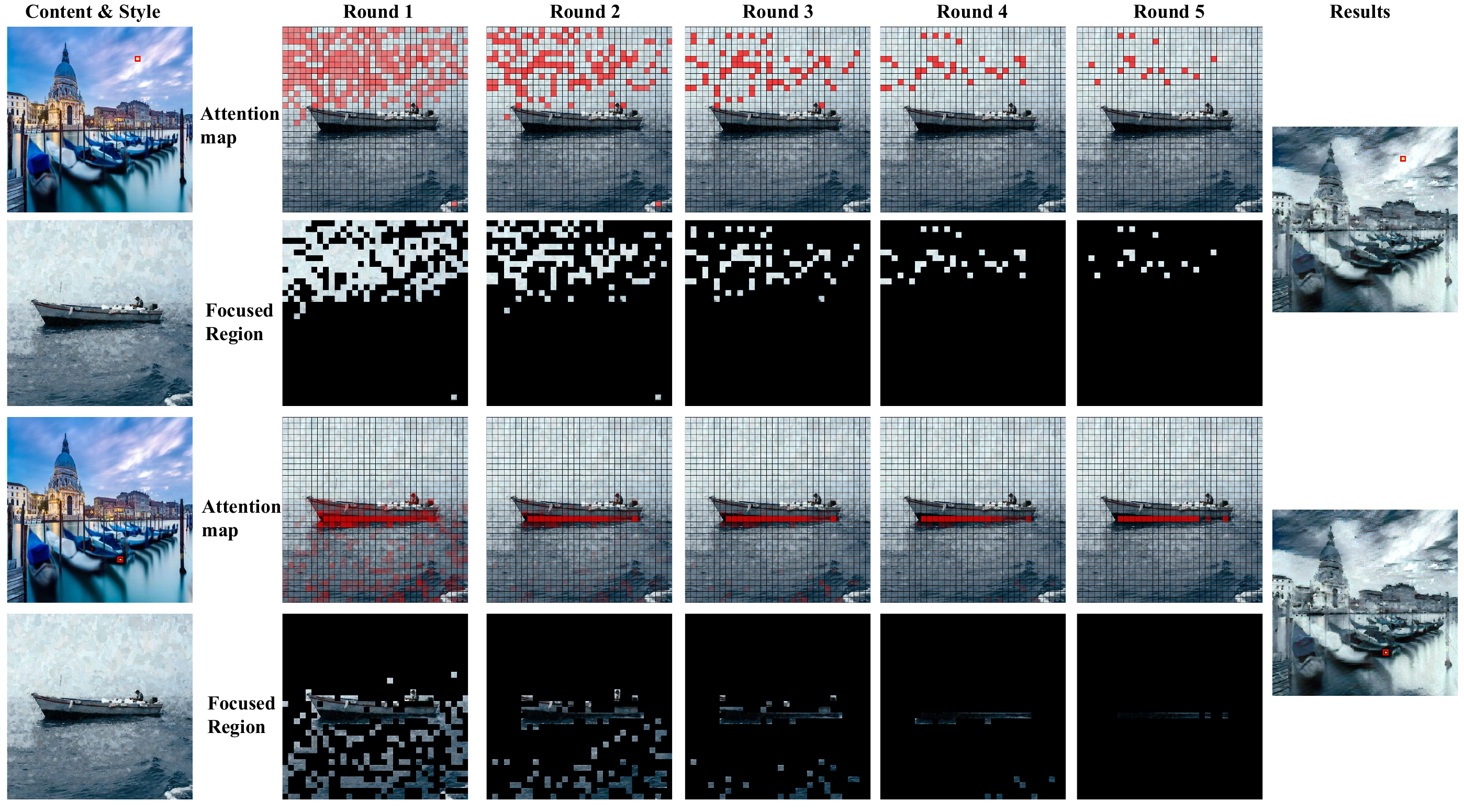}
	\caption{Additional visualizations of the attention maps and focused regions. Both content and style inputs have a resolution of $512\times512$ pixels.}
	\label{attentionvisual7}
\end{figure*}
\begin{figure*}[t]
	\centering
	\includegraphics[width=1.0\textwidth]{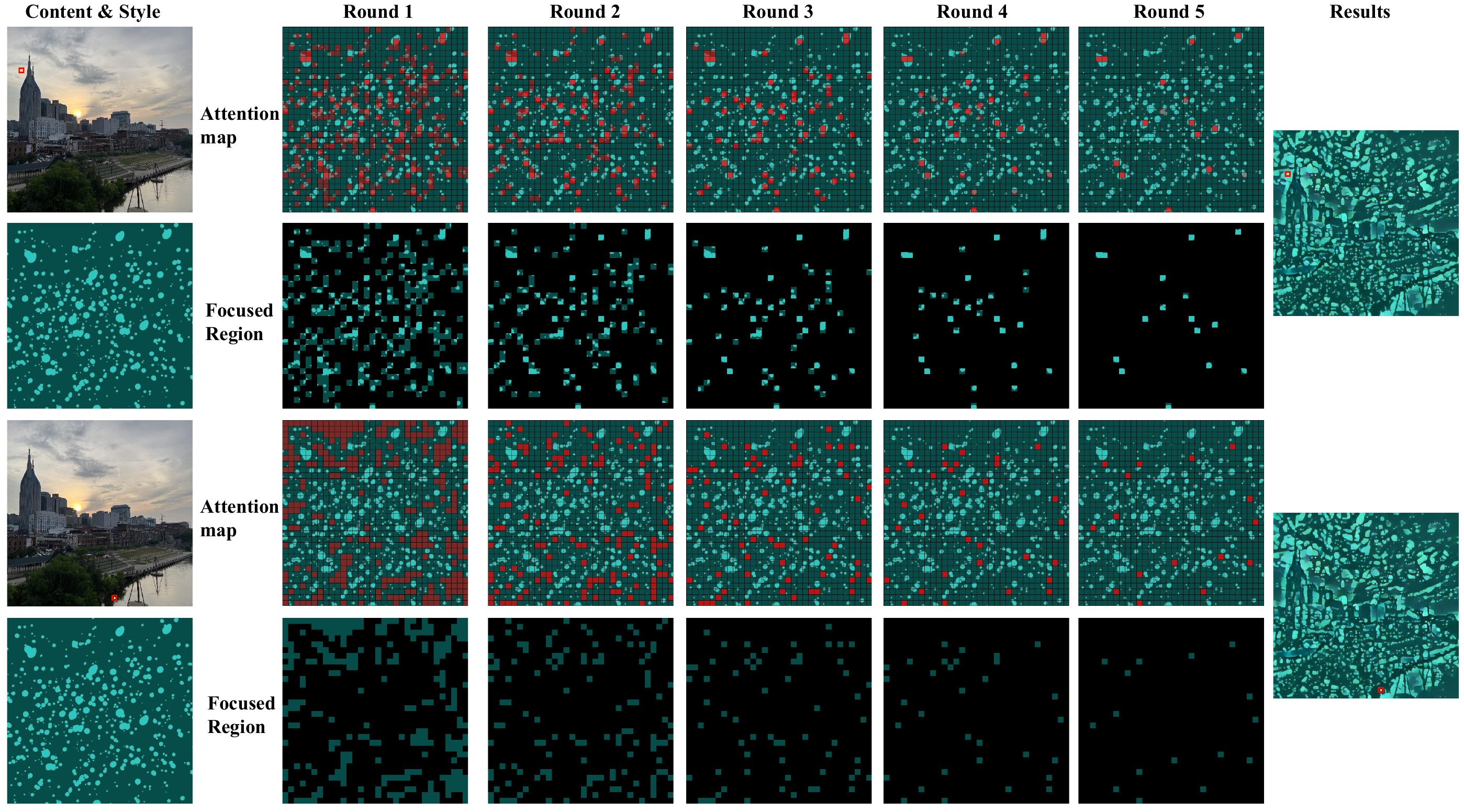}
	\caption{Additional visualizations of the attention maps and focused regions. Both content and style inputs have a resolution of $512\times512$ pixels.}
	\label{attentionvisual8}
\end{figure*}

As shown in Figs.~\ref{attentionvisual}--\ref{attentionvisual8}, we provide additional attention visualizations for content and style images at resolutions of both $256\times256$ (Fig.~\ref{attentionvisual} to Fig.~\ref{attentionvisual4}) and $512\times512$ (Fig.~\ref{attentionvisual5} to Fig.~\ref{attentionvisual8}) pixels, using a fixed patch size $p$ of $16\times16$. For both input resolutions, the numbers of style tokens retained at the five successive filtering stages are fixed at $[256, 128, 64, 32, 16]$. The red rectangles mark the query patches in the content images, and the spatially corresponding regions in the stylized outputs are also highlighted with boxes for comparison. Across successive filtering stages, ProgStyle progressively removes less relevant style tokens and retains those with appearance characteristics compatible with the content query, such as color, tone, and texture. This selective behavior is observed at both resolutions, indicating that ProgStyle maintains its ability to identify appropriate style tokens across different input scales, even as the number of candidate tokens increases. These results provide qualitative evidence that progressive filtering can select relevant style information at different resolutions while supporting the preservation of content structure.

\section{Additional stylization results}

\begin{figure*}[t]
	\centering
	\includegraphics[width=1.0\textwidth]{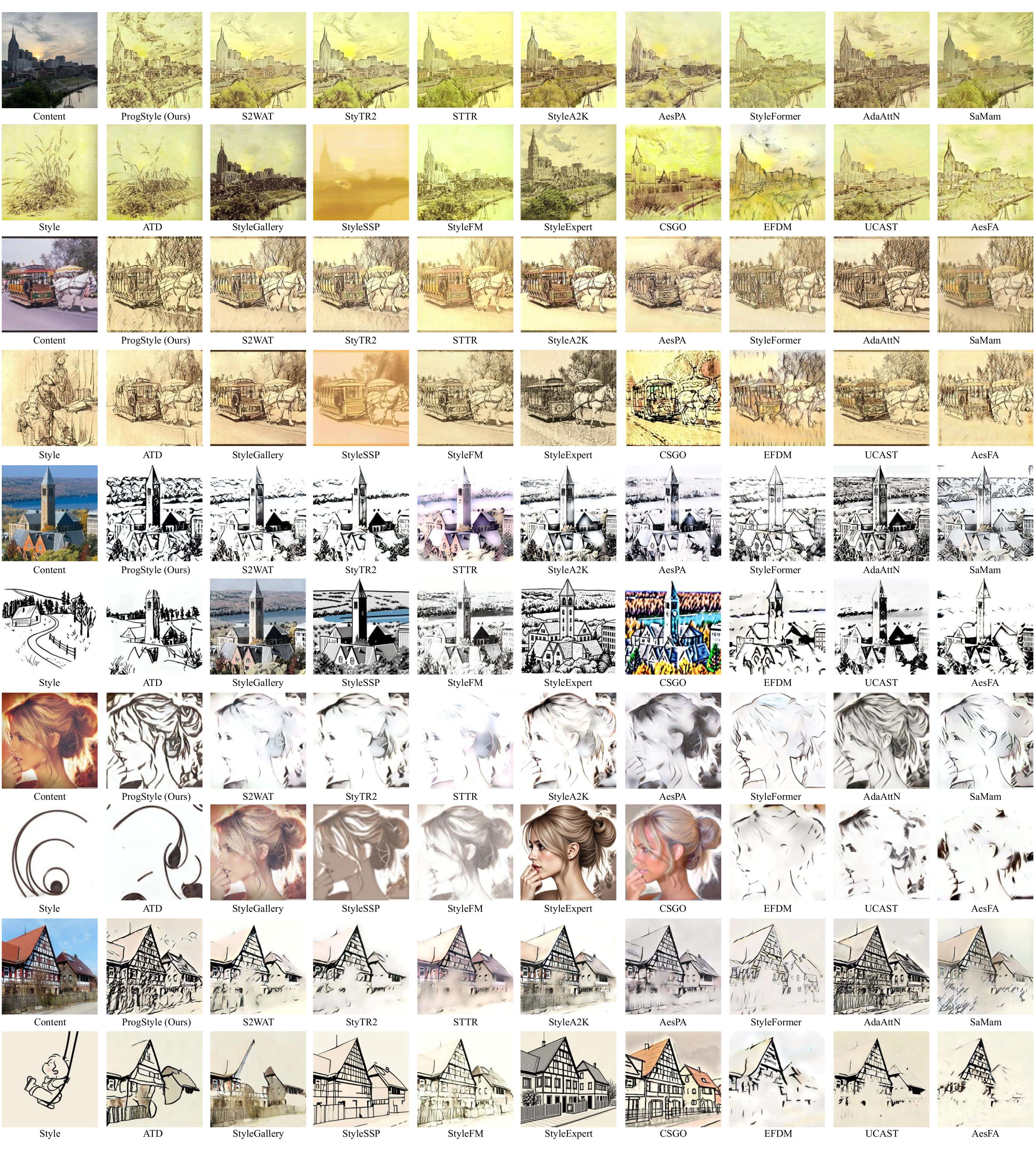}
	\caption{Additional qualitative comparison results with recent  competing methods.}
	\label{supple_visual1}
\end{figure*}

\begin{figure*}[t]
	\centering
	\includegraphics[width=1.0\textwidth]{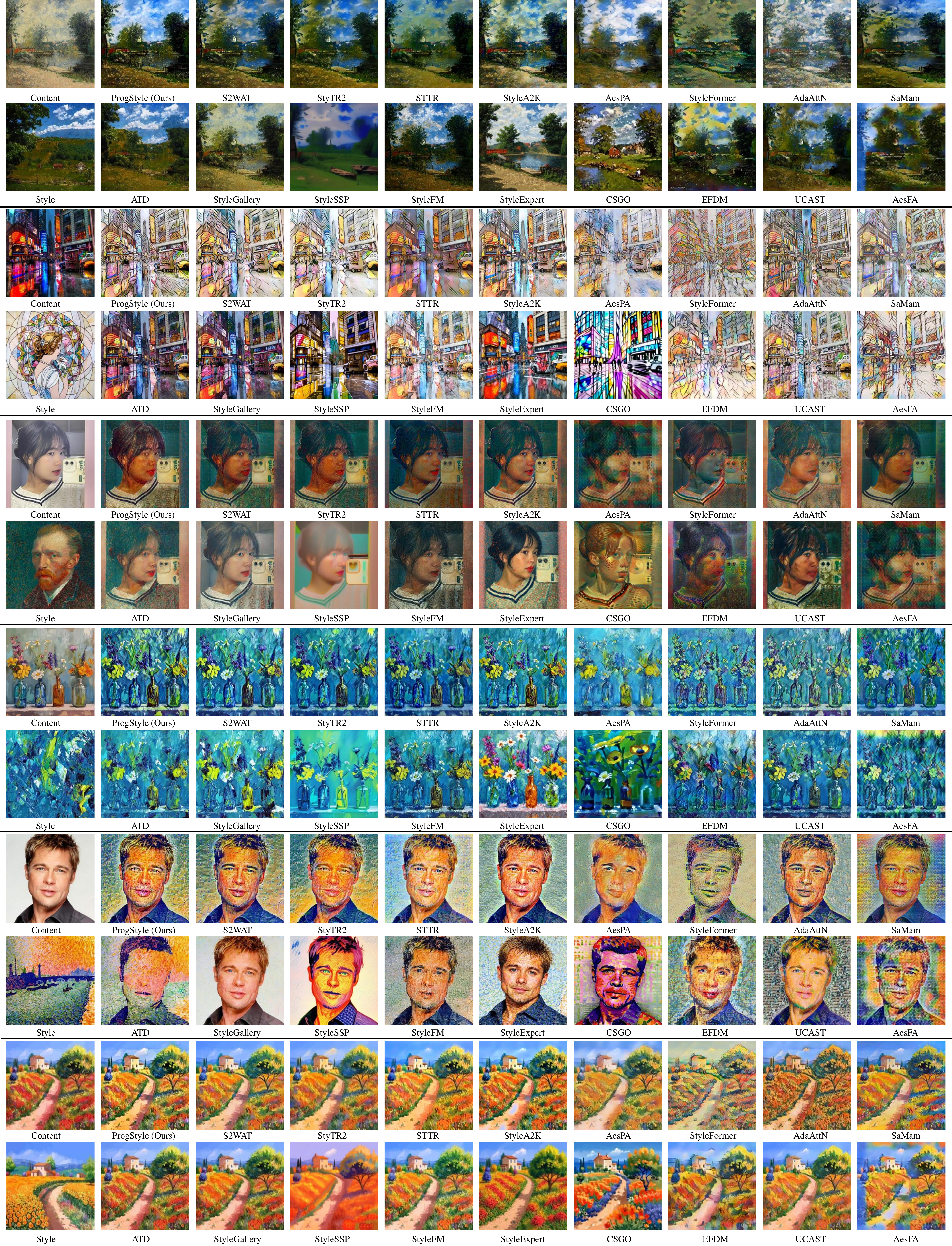}
	\caption{Additional qualitative comparison results with recent  competing methods.}
	\label{supple_visual2}
\end{figure*}

\begin{figure*}[t]
	\centering
	\includegraphics[width=1.0\textwidth]{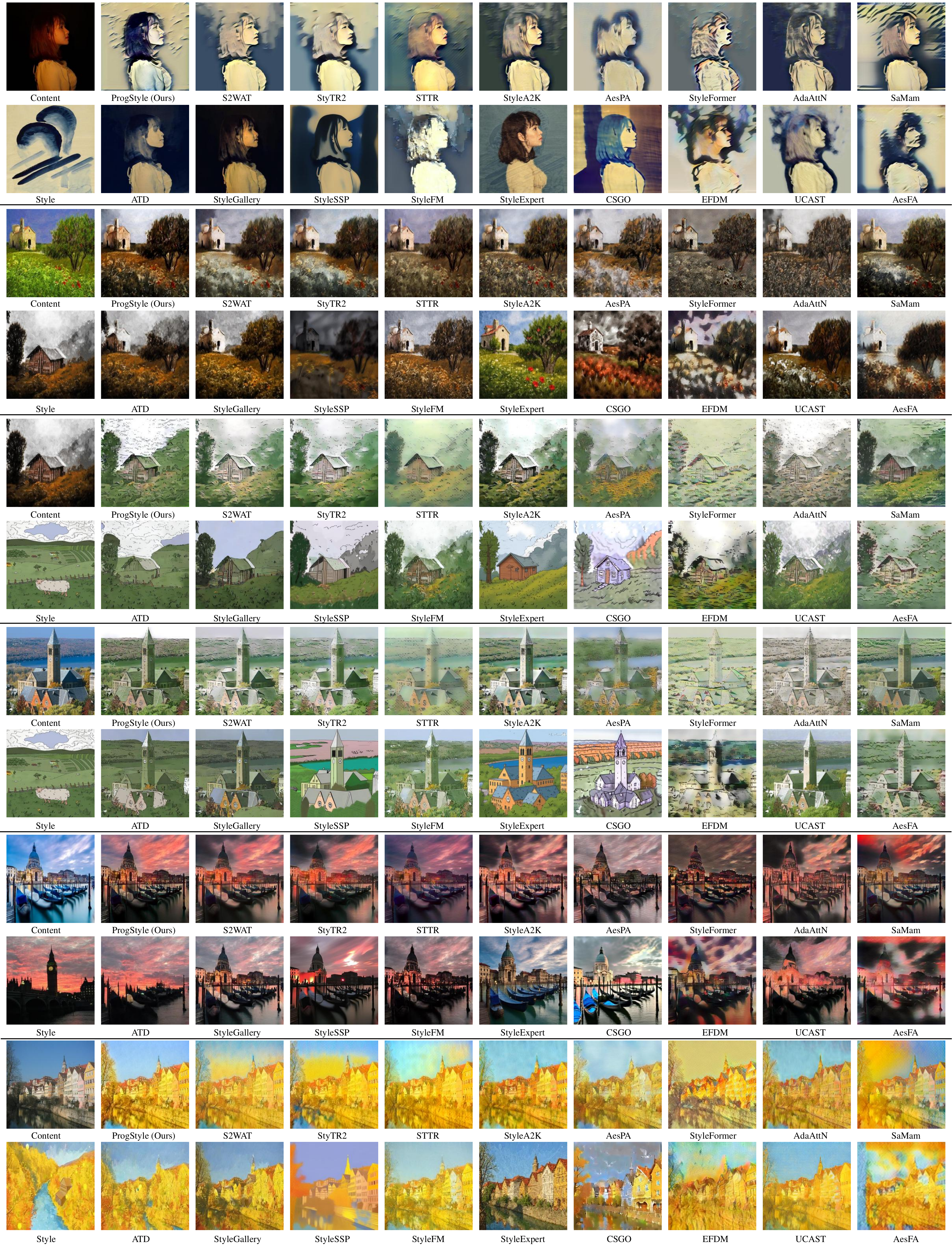}
	\caption{Additional qualitative comparison results with recent  competing methods.}
	\label{supple_visual3}
\end{figure*}

\begin{figure*}[t]
	\centering
	\includegraphics[width=1.0\textwidth]{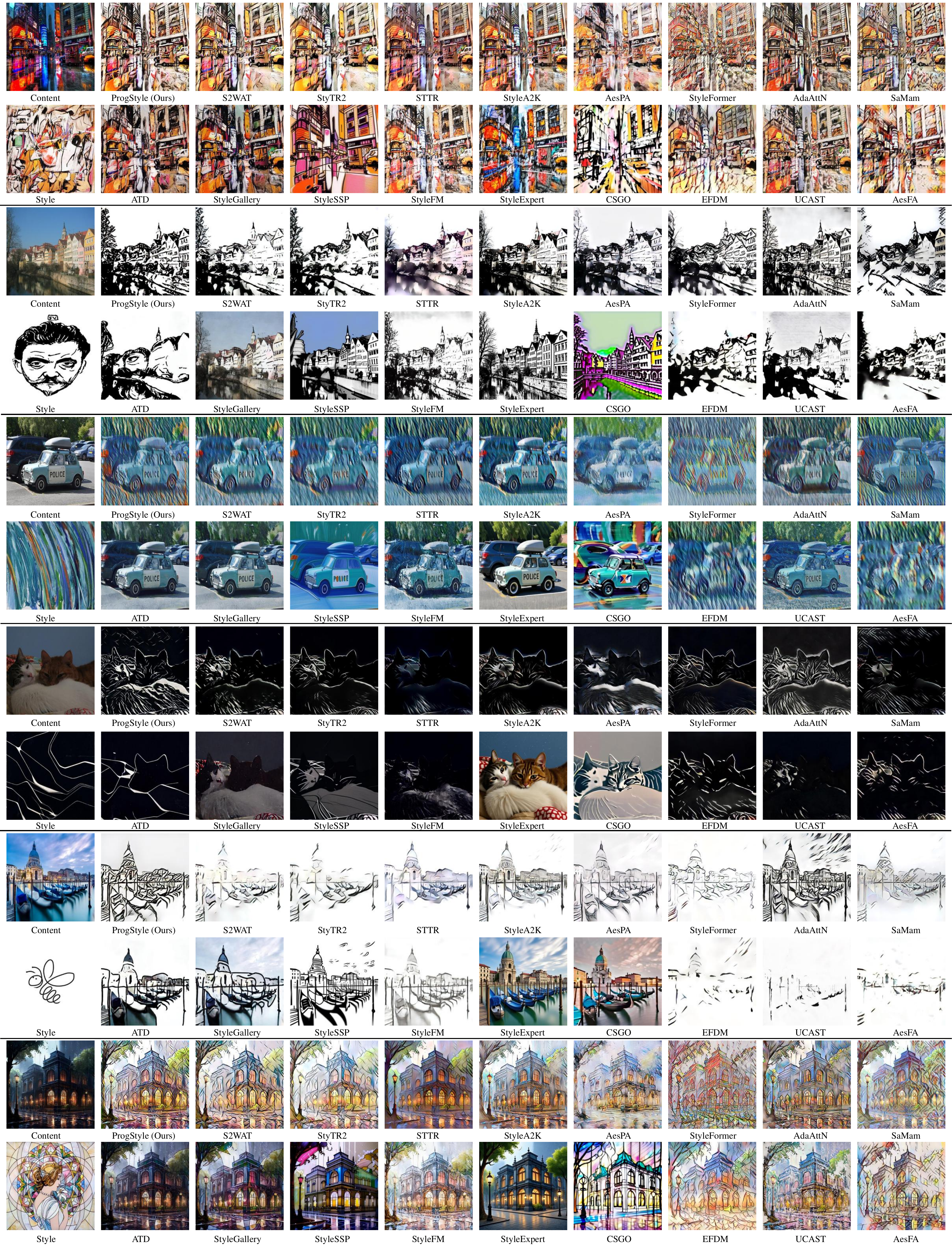}
	\caption{Additional qualitative comparison results with recent  competing methods.}
	\label{supple_visual4}
\end{figure*}

\begin{figure*}[t]
	\centering
	\includegraphics[width=1.0\textwidth]{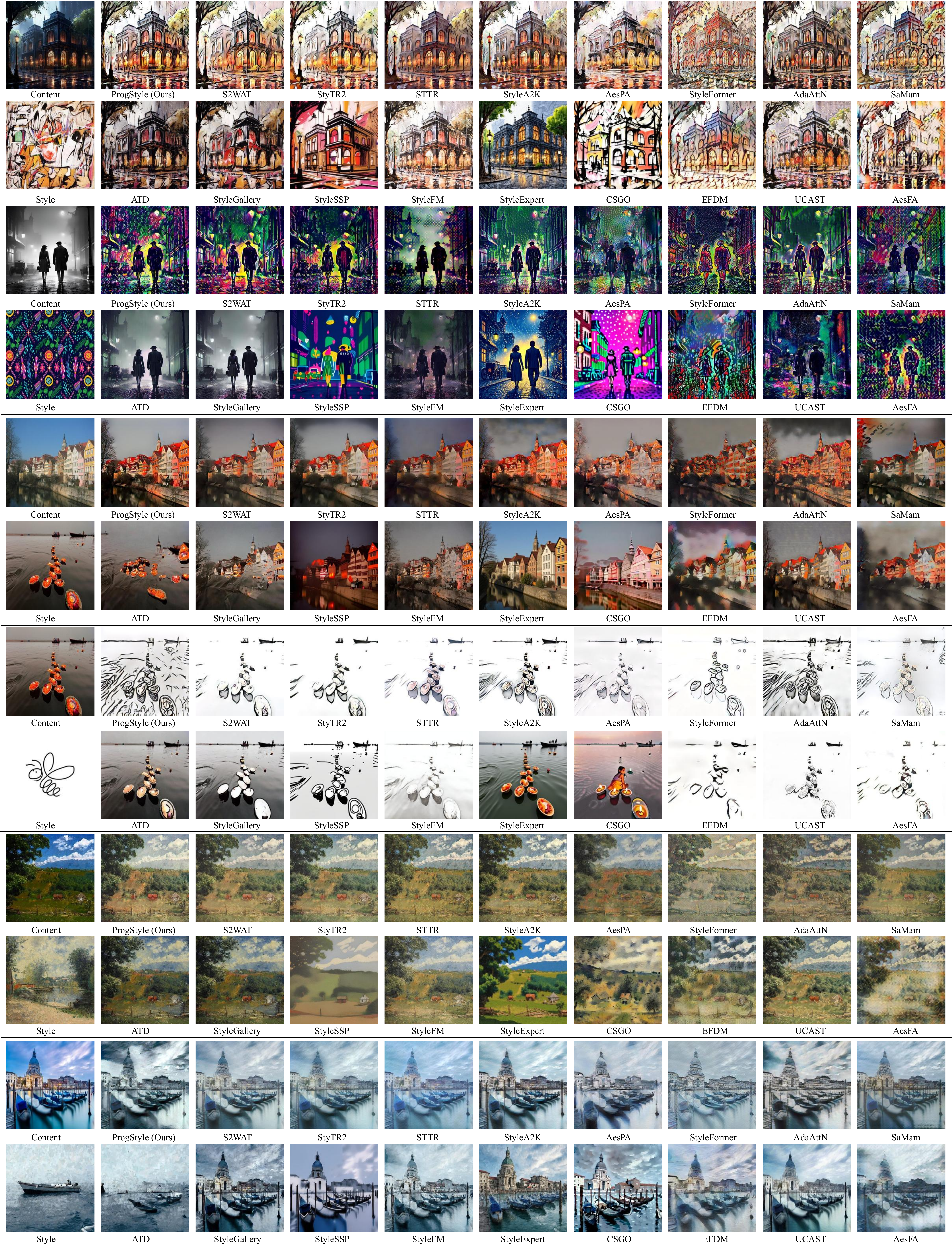}
	\caption{Additional qualitative comparison results with recent  competing methods.}
	\label{supple_visual5}
\end{figure*}

\begin{figure*}[t]
	\centering
	\includegraphics[width=1.0\textwidth]{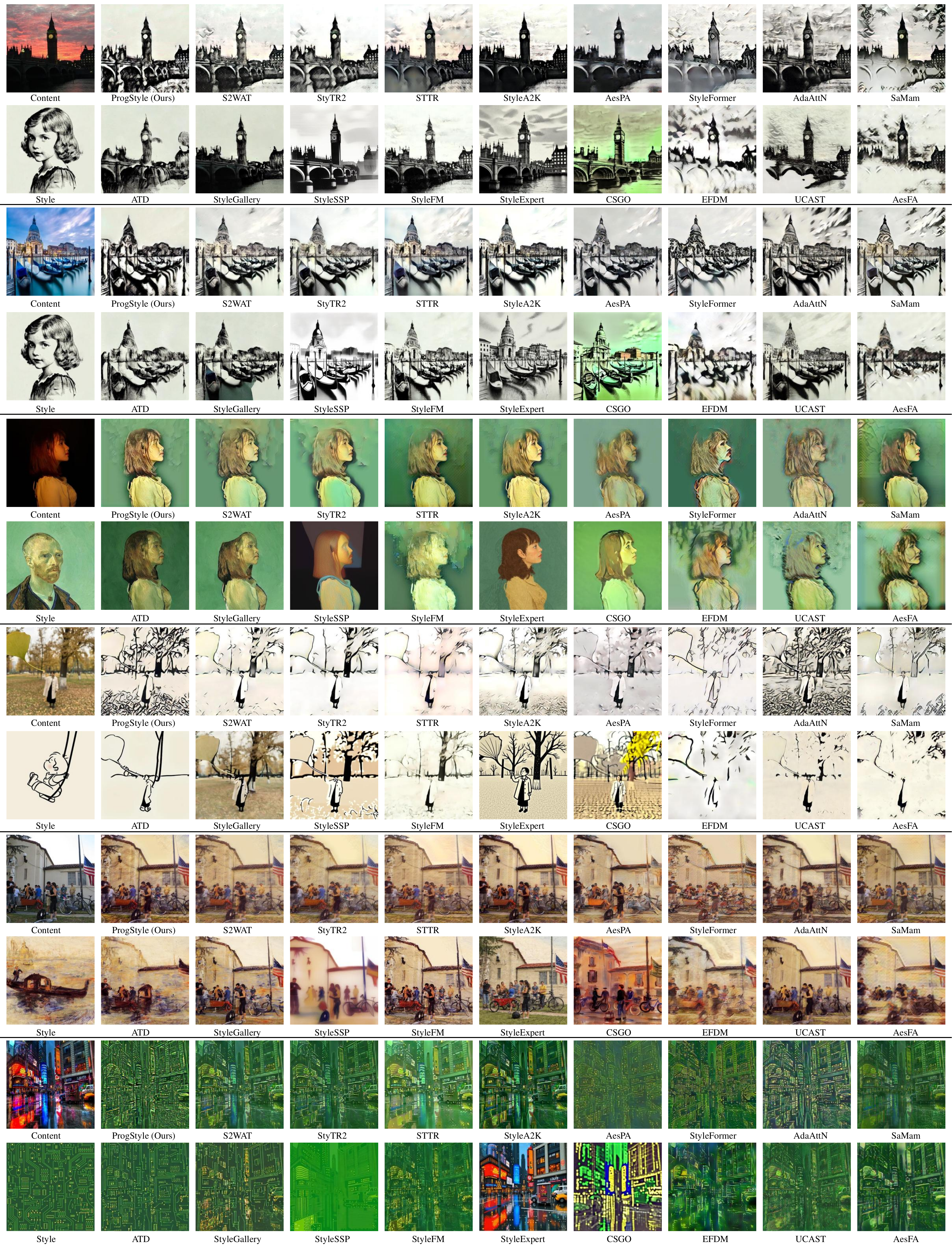}
	\caption{Additional qualitative comparison results with recent  competing methods.}
	\label{supple_visual6}
\end{figure*}

\begin{figure*}[t]
	\centering
	\includegraphics[width=1.0\textwidth]{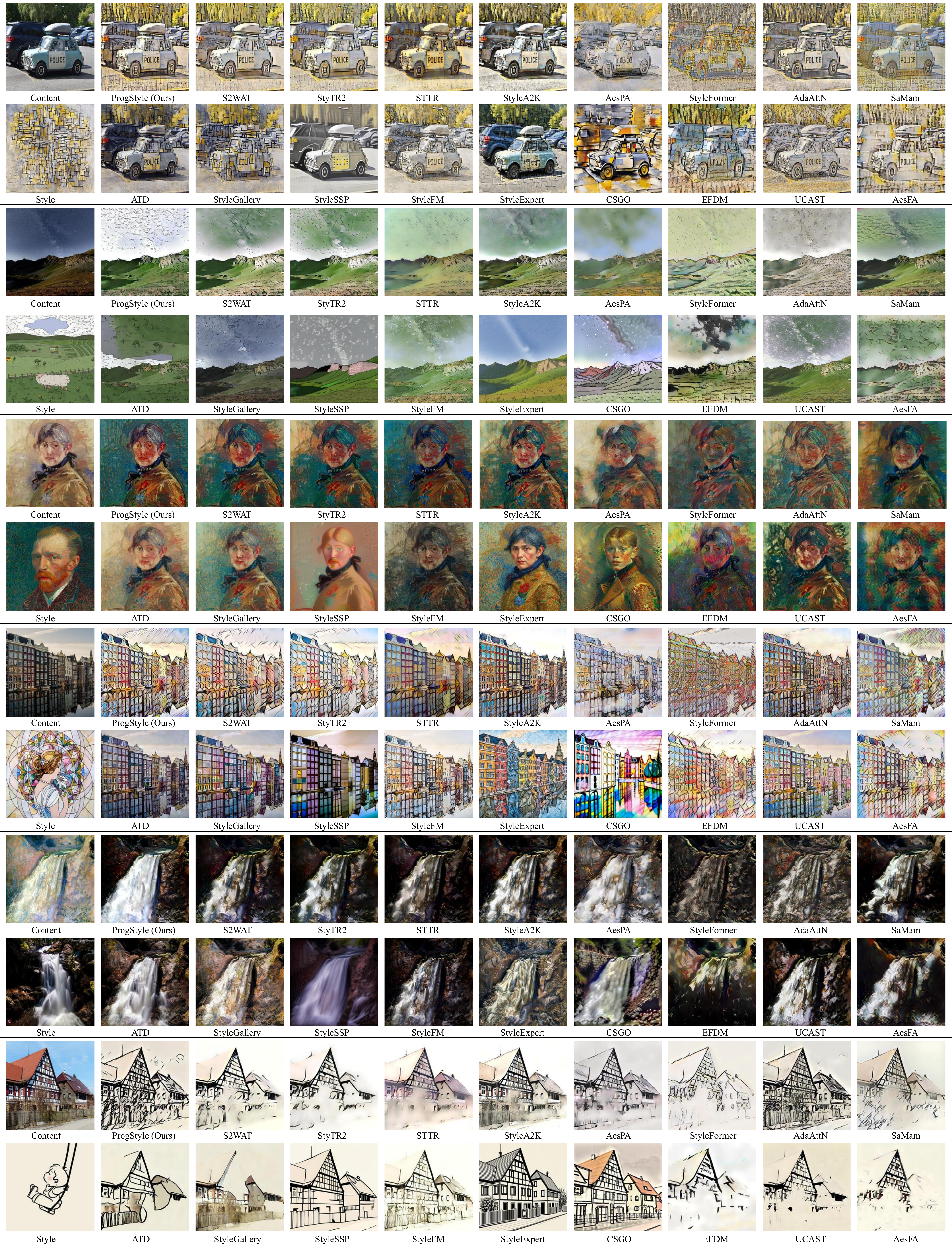}
	\caption{Additional qualitative comparison results with recent  competing methods.}
	\label{supple_visual7}
\end{figure*}

\begin{figure*}[t]
	\centering
	\includegraphics[width=1.0\textwidth]{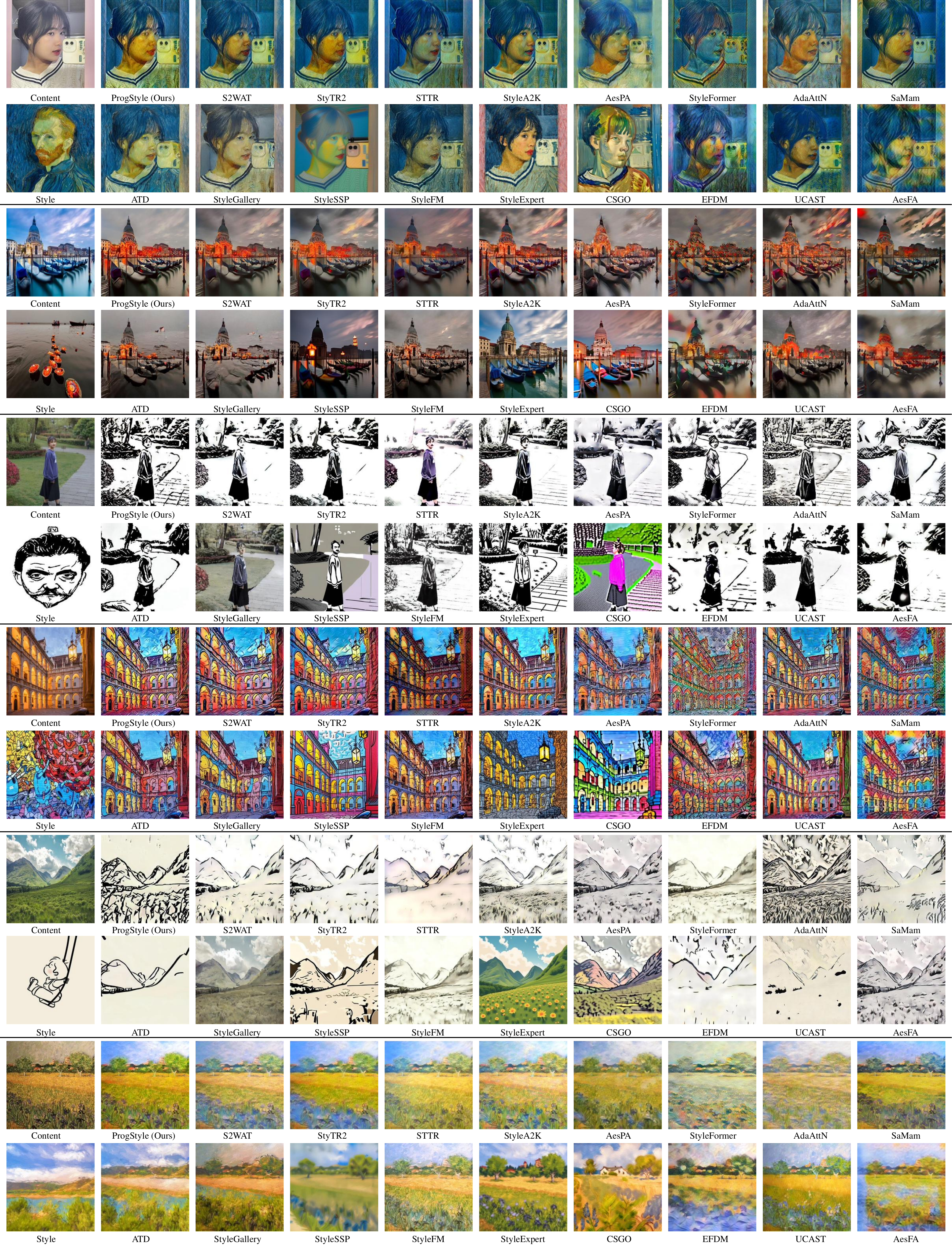}
	\caption{Additional qualitative comparison results with recent  competing methods.}
	\label{supple_visual8}
\end{figure*}

\begin{figure*}[t]
	\centering
	\includegraphics[width=1.0\textwidth]{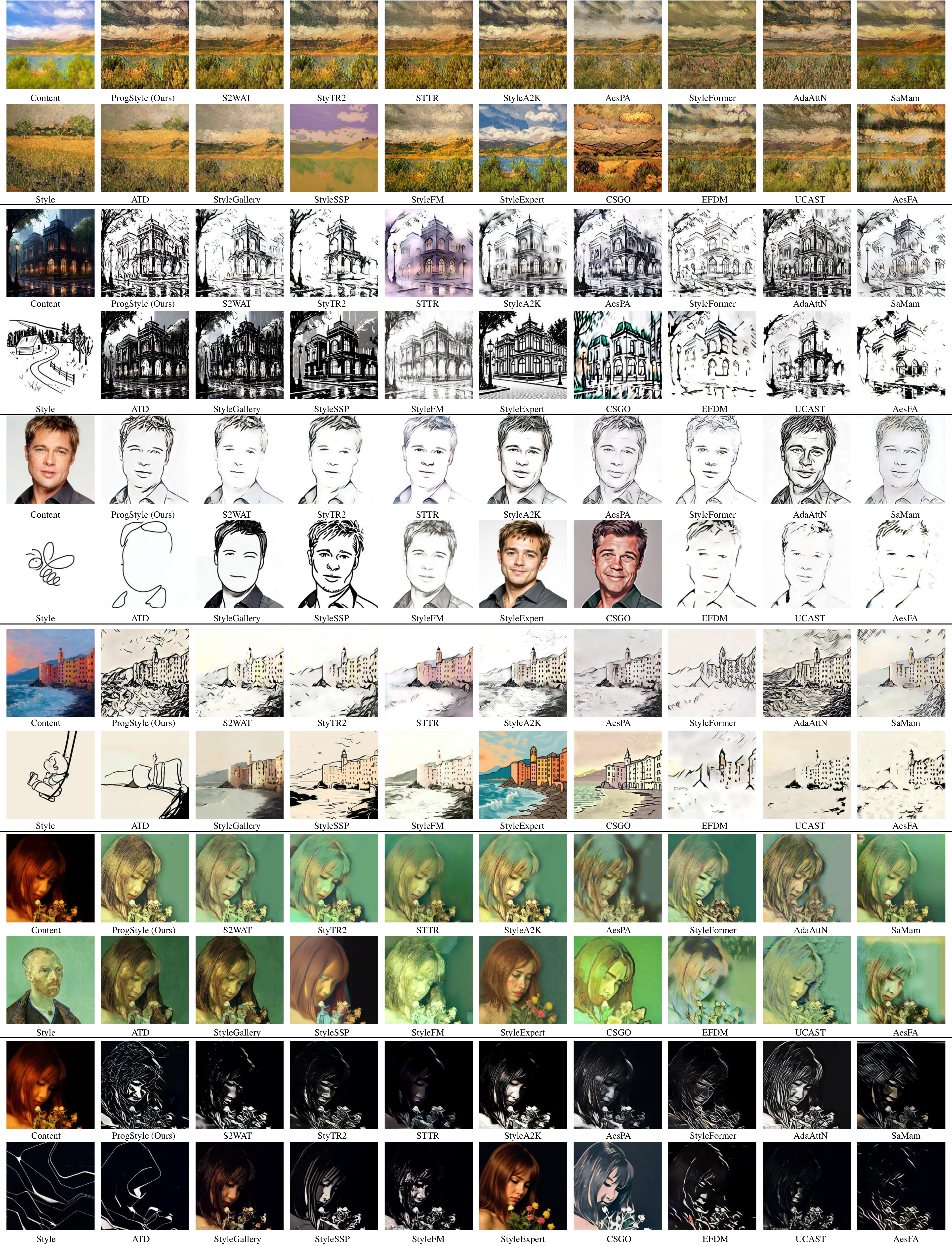}
	\caption{Additional qualitative comparison results with recent  competing methods.}
	\label{supple_visual9}
\end{figure*}

\begin{figure*}[t]
	\centering
	\includegraphics[width=1.0\textwidth]{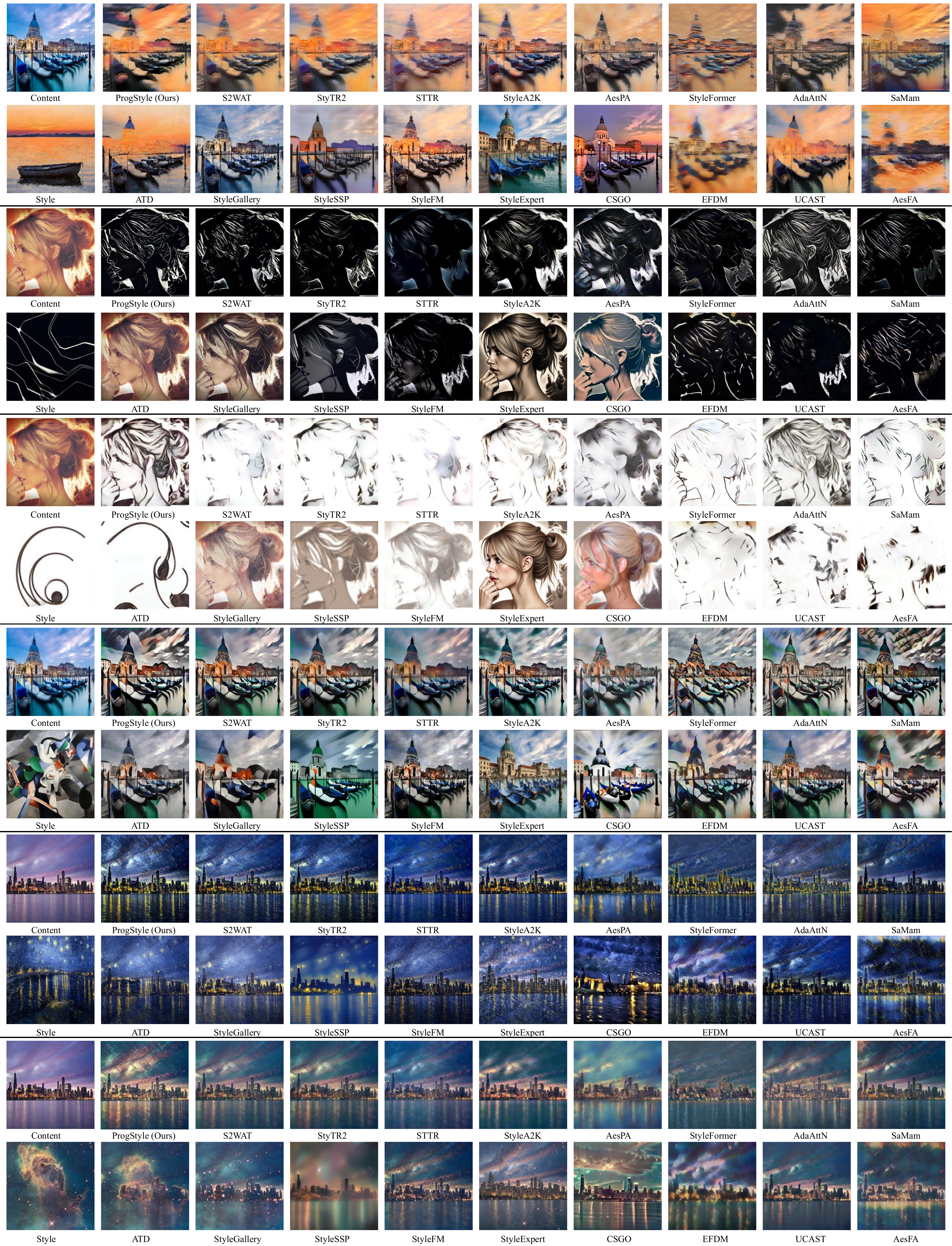}
	\caption{Additional qualitative comparison results with recent  competing methods.}
	\label{supple_visual10}
\end{figure*}

\begin{figure*}[t]
	\centering
	\includegraphics[width=1.0\textwidth]{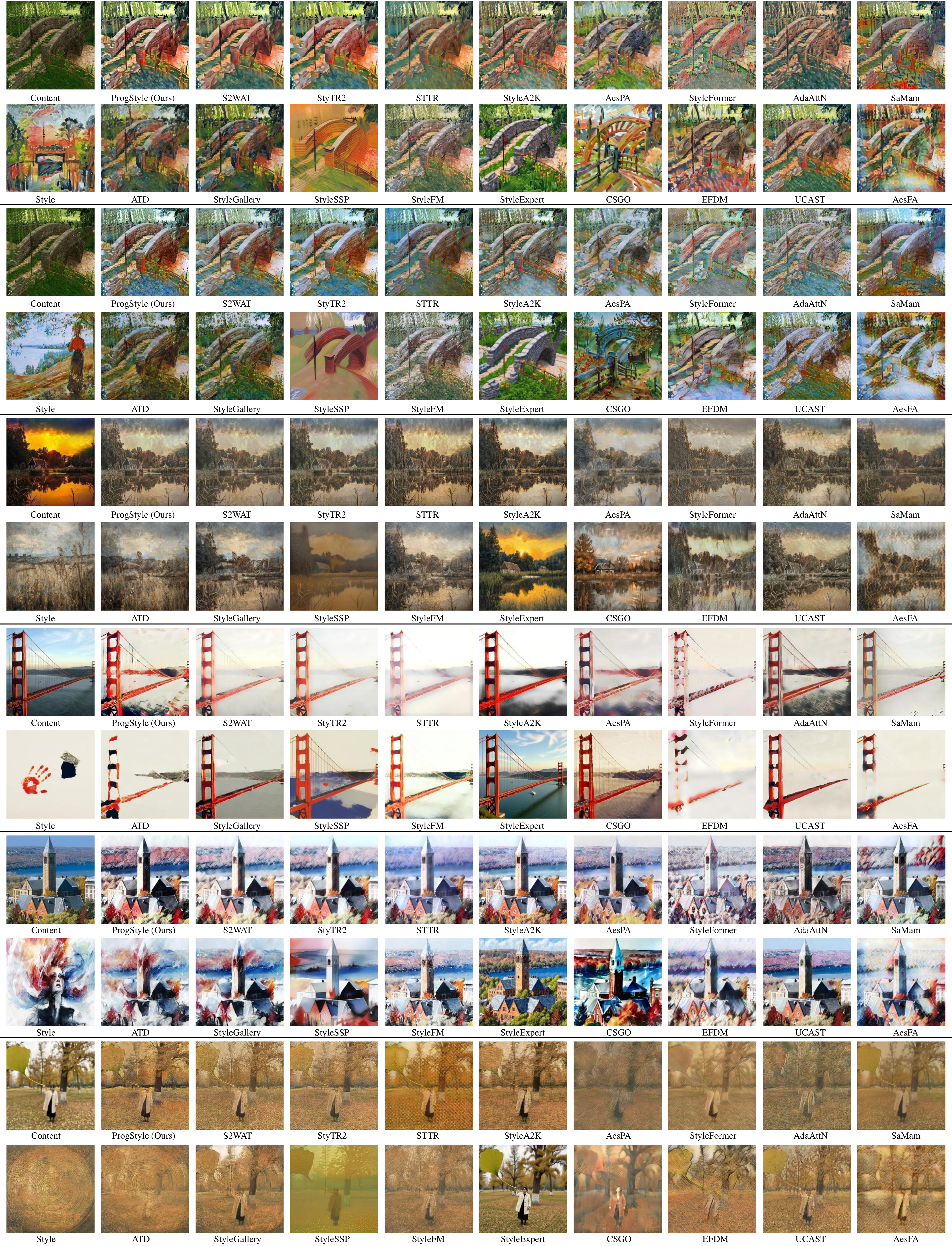}
	\caption{Additional qualitative comparison results with recent  competing methods.}
	\label{supple_visual11}
\end{figure*}

\begin{figure*}[t]
	\centering
	\includegraphics[width=1.0\textwidth]{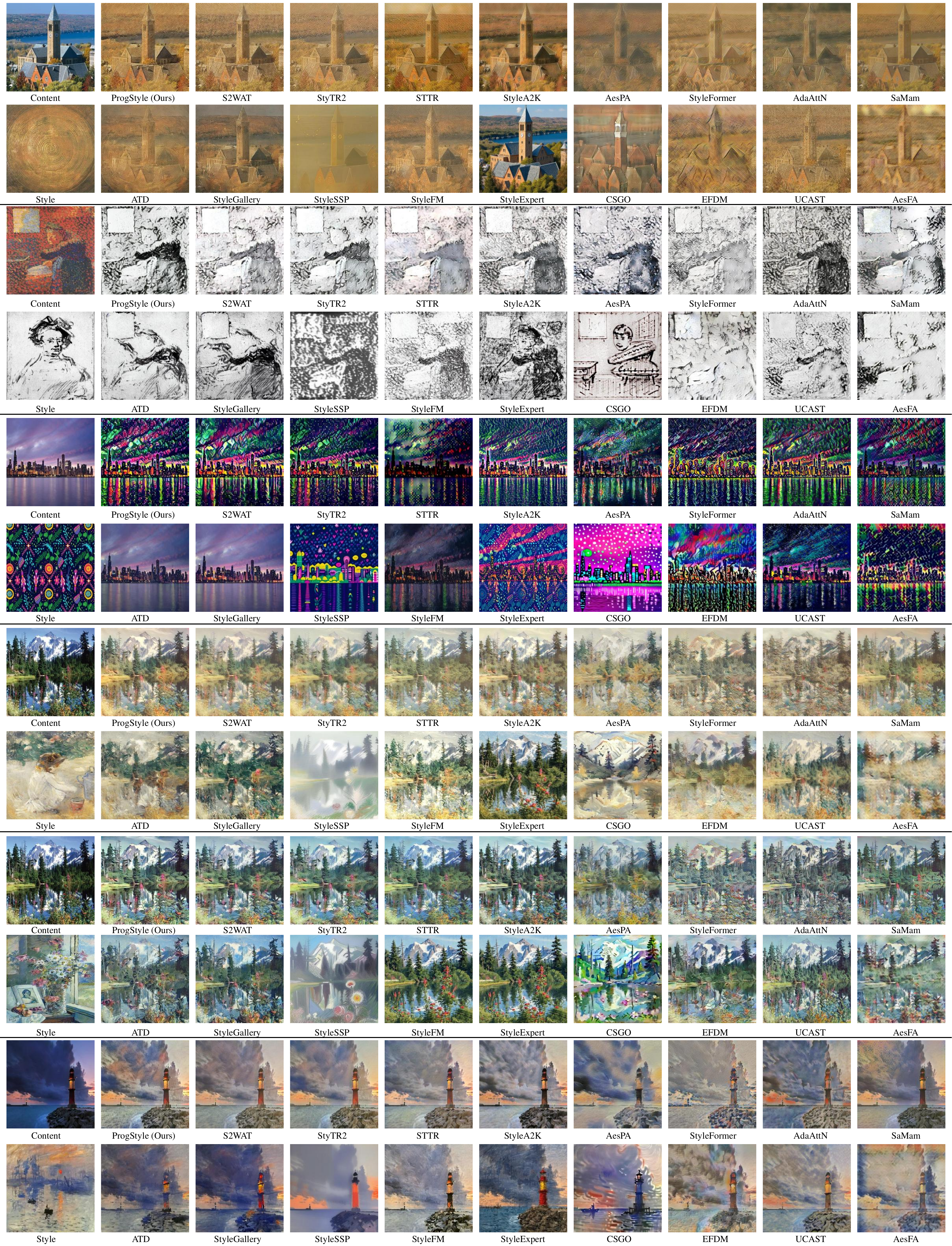}
	\caption{Additional qualitative comparison results with recent  competing methods.}
	\label{supple_visual12}
\end{figure*}

\begin{figure*}[t]
	\centering
	\includegraphics[width=1.0\textwidth]{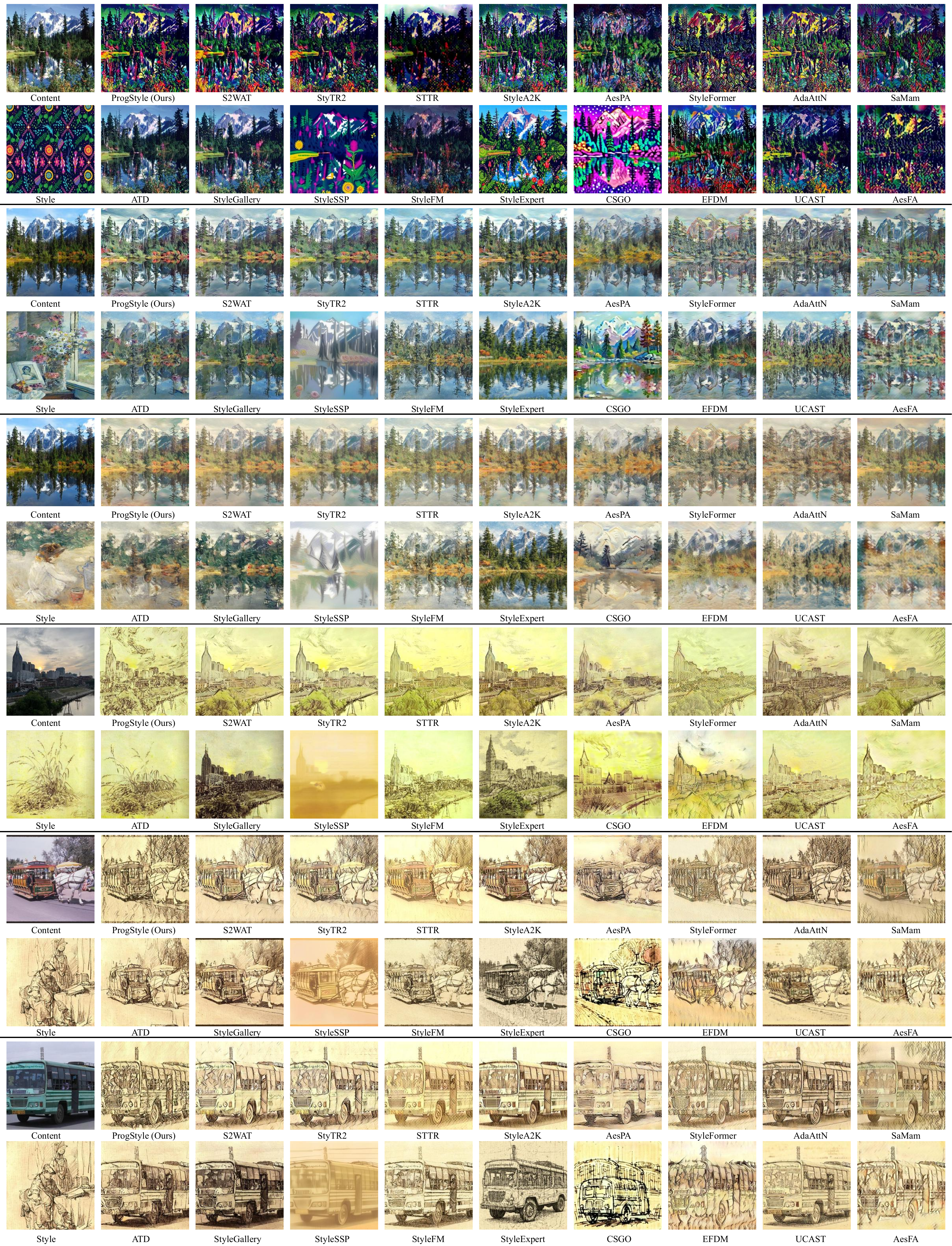}
	\caption{Additional qualitative comparison results with recent  competing methods.}
	\label{supple_visual13}
\end{figure*}

\begin{figure*}[t]
	\centering
	\includegraphics[width=1.0\textwidth]{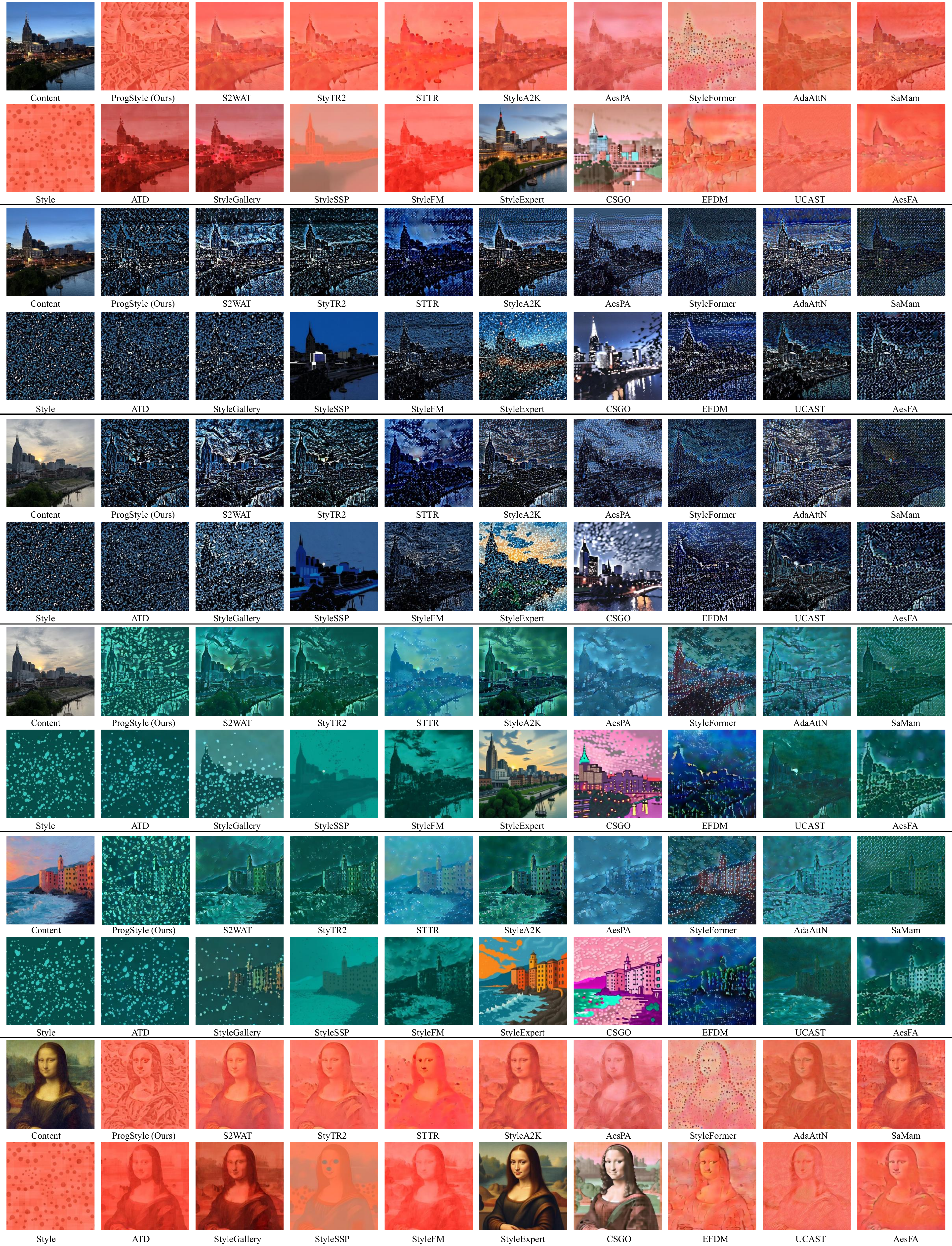}
	\caption{Additional qualitative comparison results with recent  competing methods.}
	\label{supple_visual14}
\end{figure*}

\begin{figure*}[t]
	\centering
	\includegraphics[width=1.0\textwidth]{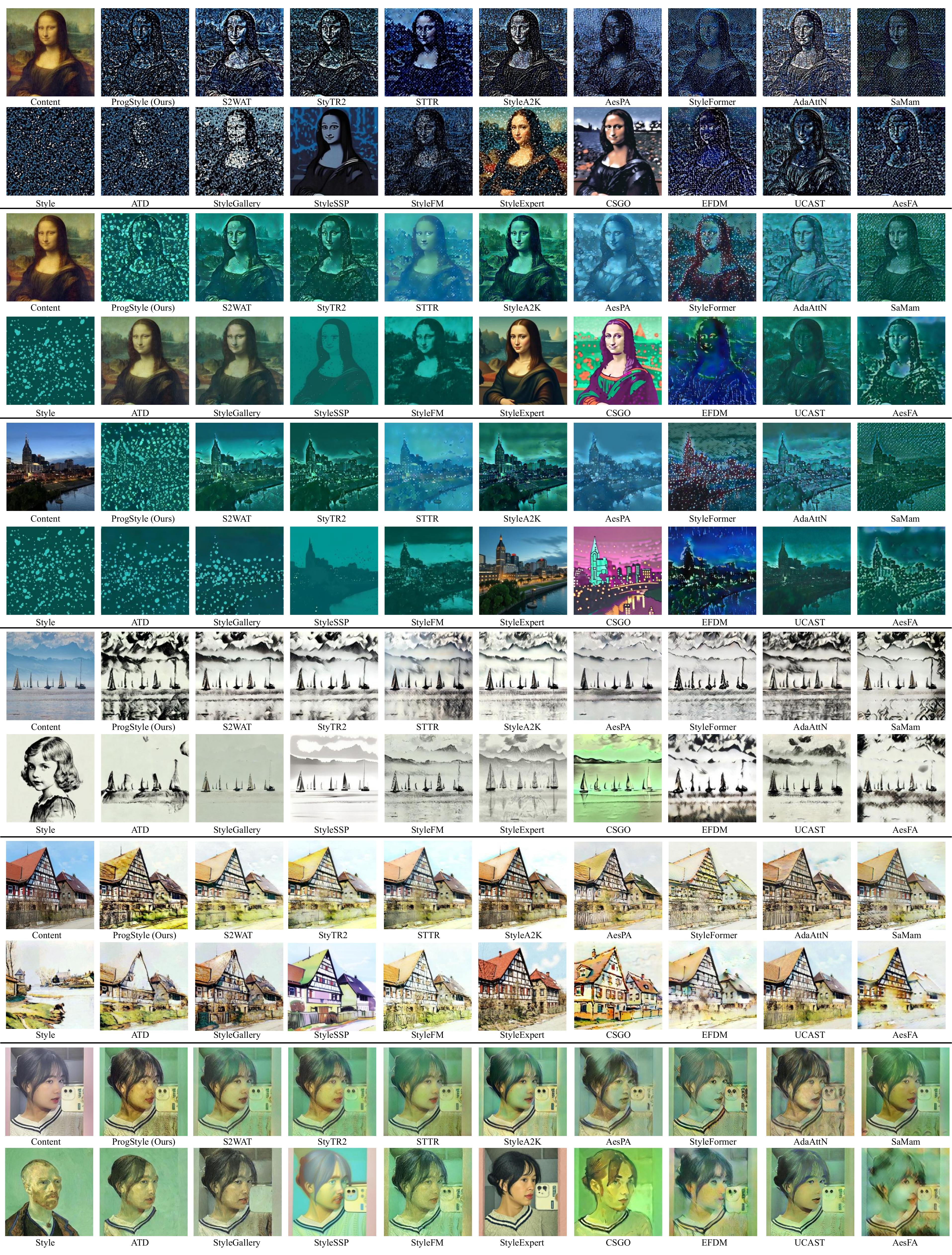}
	\caption{Additional qualitative comparison results with recent  competing methods.}
	\label{supple_visual15}
\end{figure*}

\begin{figure*}[t]
	\centering
	\includegraphics[width=1.0\textwidth]{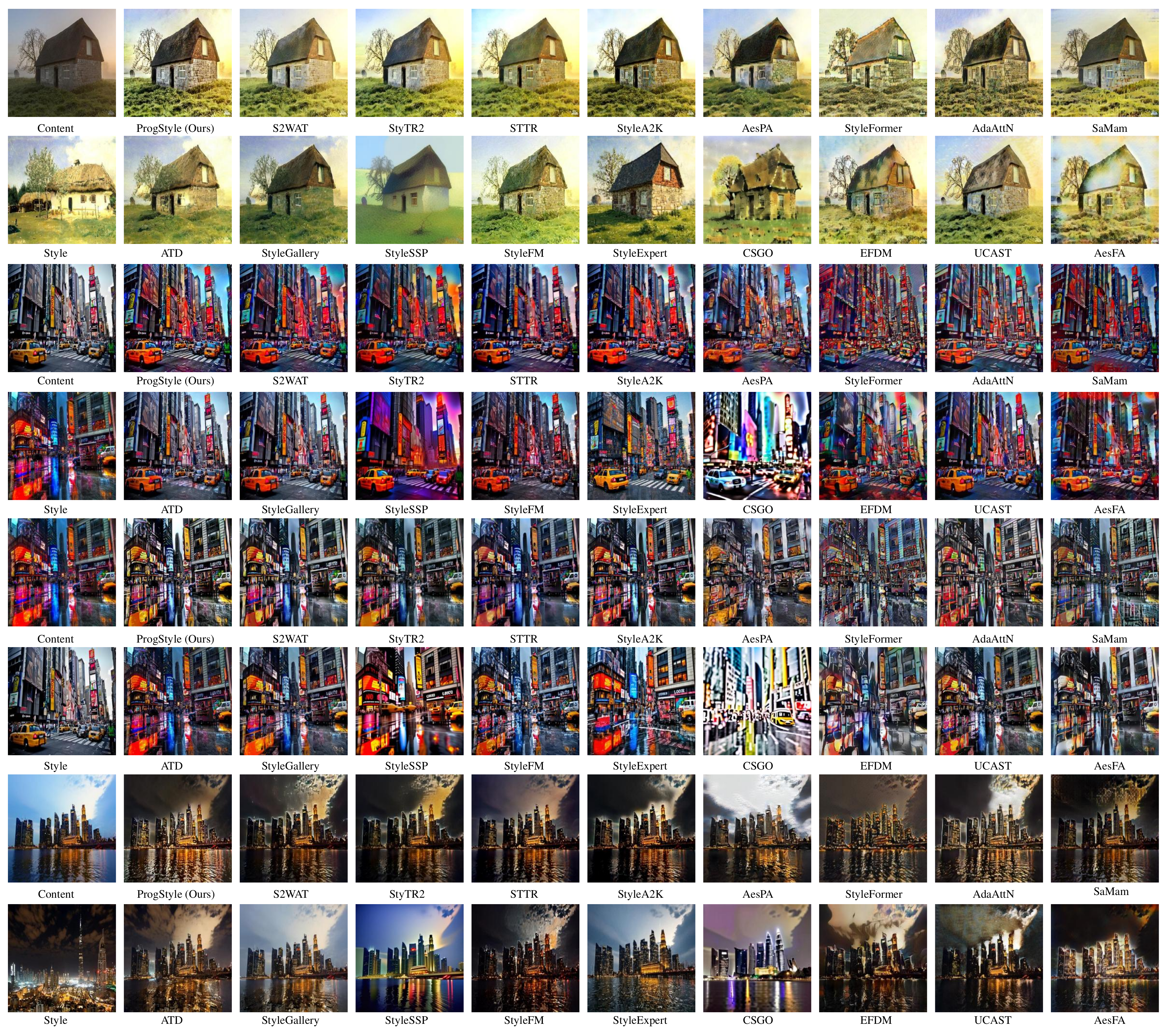}
	\caption{Additional qualitative comparison results with recent  competing methods on photorealistic style transfer.}
	\label{supple_visual16}
\end{figure*}

\begin{figure*}[t]
	\centering
	\includegraphics[width=1.0\textwidth]{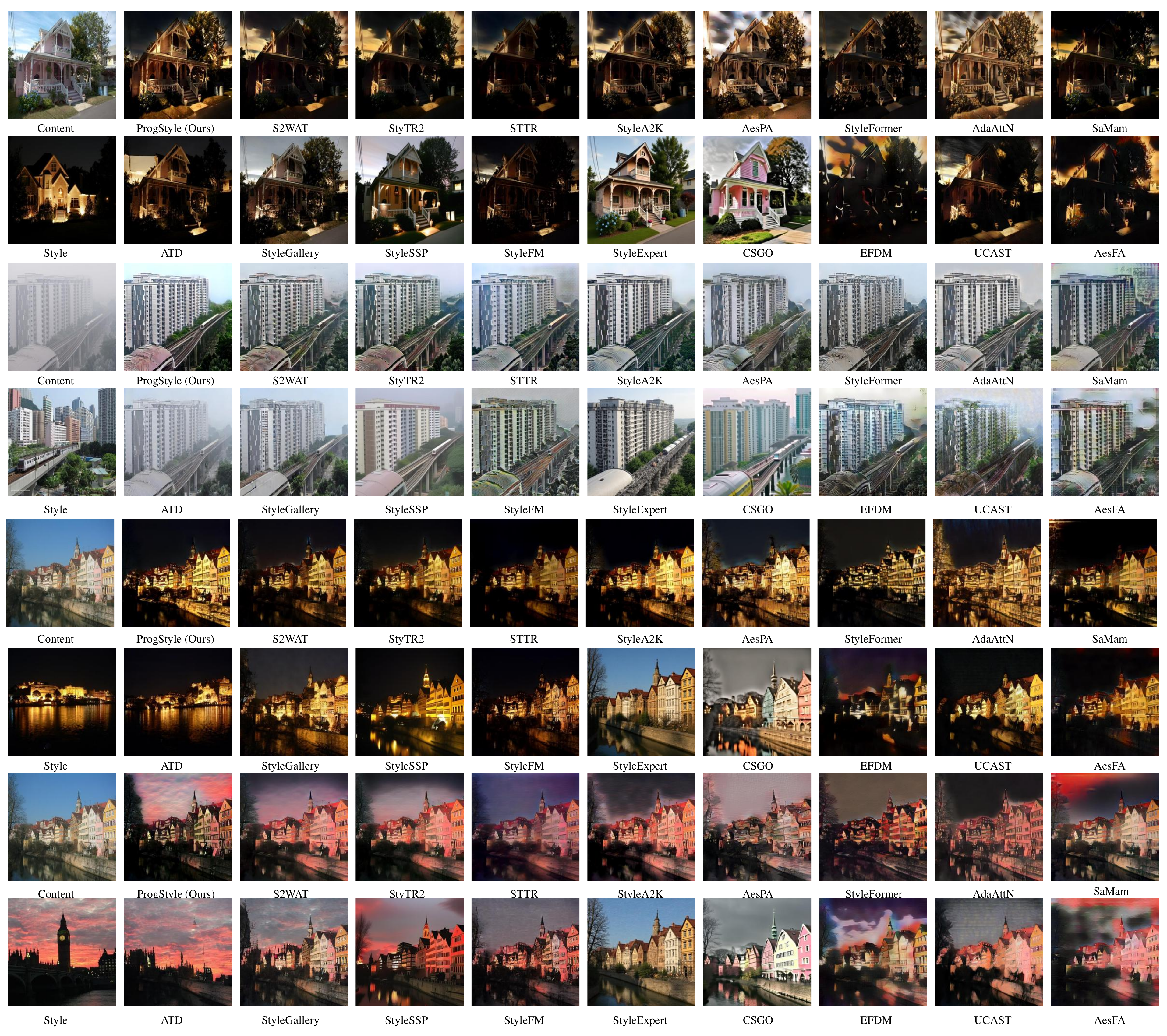}
	\caption{Additional qualitative comparison results with recent  competing methods on photorealistic style transfer.}
	\label{supple_visual17}
\end{figure*}

From Fig.~\ref{supple_visual1} to Fig.~\ref{supple_visual15}, we demonstrate additional qualitative comparisons with state-of-the-art methods. Figs.~\ref{supple_visual16} and \ref{supple_visual17} further present results of photorealistic style transfer. It can be observed that our ProgStyle is able to maintain content details and reproduce sufficient style patterns in stylized images. In contrast, other methods alter the content structure, fail to capture style properties, and introduce artifacts into the generated images.


\end{document}